\documentclass[10pt]{article}
\usepackage[letterpaper,textwidth=5.5in,textheight=9in,top=1in,headsep=0.25in]{geometry}
\usepackage{times}
\usepackage[round]{natbib}
\usepackage{microtype}
\usepackage{graphicx}
\usepackage{booktabs}
\usepackage{hyperref}

\usepackage{xurl}

\usepackage[utf8]{inputenc}
\usepackage[T1]{fontenc}
\usepackage{xcolor}
\usepackage{amsmath,amssymb}
\usepackage{enumitem}
\usepackage{pifont}
\usepackage{longtable}
\usepackage{array}
\usepackage{framed}
\hypersetup{pdfsubject={},pdftitle={Preserving Human Understanding by Compressing for the Reader: A Case Study on the Lean Proof of the Riemann Hypothesis},pdfauthor={Zhou Ziheng, Demetri Terzopoulos, Ying Nian Wu},colorlinks=true,linkcolor=blue!50!black,citecolor=blue!50!black,urlcolor=blue!50!black}

\newcommand{\lean}[1]{\texttt{#1}}
\newcommand{\circled}[1]{\ding{\numexpr171+#1\relax}}

\usepackage{titlesec}
\titleformat{\section}{\large\bfseries}{\thesection}{1em}{}
\titleformat{\subsection}{\normalsize\bfseries}{\thesubsection}{1em}{}
\titleformat{\subsubsection}{\normalsize\bfseries}{\thesubsubsection}{1em}{}
\titlespacing*{\section}{0pt}{1.6ex plus .5ex}{1ex}
\titlespacing*{\subsection}{0pt}{1.3ex plus .4ex}{0.8ex}
\titlespacing*{\subsubsection}{0pt}{1.1ex plus .3ex}{0.6ex}
\renewenvironment{abstract}{\begin{center}\large\bfseries Abstract\end{center}\vspace{-0.6ex}\begin{list}{}{\leftmargin=0.5in\rightmargin=0.5in}\item\relax}{\end{list}\vspace{1ex}}
\usepackage{fancyhdr}
\usepackage{fontawesome5}
\begin{document}

\begin{center}
\rule{\textwidth}{4pt}\\[0.25in]
{\fontsize{13.5}{18}\selectfont\bfseries Preserving Human Understanding by Compressing for the Reader:\\
A Case Study on the Lean Proof of the Riemann Hypothesis\par}
\vspace{0.2in}\rule{\textwidth}{1pt}\\[0.3in]
{\bfseries Zhou Ziheng}$^{*}$\qquad{\bfseries Demetri Terzopoulos}\qquad{\bfseries Ying Nian Wu}\\[2pt]
University of California, Los Angeles\\[2pt]
{\small $^{*}$Correspondence: \texttt{josephziheng@ucla.edu}}\\[2pt]
{\small \href{https://josephzz.github.io/Understanding-the-Riemann-Hypothesis-Proof/}{\faGlobe\ Project page}\quad\href{https://github.com/JosephZZ/Lean-Proofs-To-Math}{\faGithub\ Code}}
\end{center}
\vspace{0.15in}

\begin{abstract}
Levent Alpöge's Lean proof of the Riemann Hypothesis, written with Claude, has been checked by a computer, yet no person can read it: about 71k lines of code and 30k declarations. To preserve human understanding of such a result, we want mathematicians to grasp its key ideas and how they fit together, while still being able to check any step. Starting from the view that understanding is compression for a particular reader, we write explanation as a rate--distortion problem and identify four choices it must make: in what language, for which reader, at what level of detail, and how much at a time. Answering them for this proof, we take human mathematical language and a mathematics graduate student as the reader, simulated by AI models in testing, and compress the proof at two levels of detail, giving two deliverables. The first, the Proof Breakdown, loses nothing: it splits the proof into 113 theorems, each summed up in one paragraph from which a model can rebuild its proof, and each written out in full and rebuilt in Lean, which also exposed 32 issues in the original's names and documentation, none a logical error. The second, the Proof Roadmap, deliberately drops detail: built on the first, it walks through the whole argument in seven boxes, explains the steps no one would guess, and links each box to the theorems behind it. The method is not specific to mathematics: it is a general way of preserving human understanding of machine-produced results that go beyond what people can read, turning them into something people can understand and check.
\end{abstract}

\begin{figure*}[t]
  \centering
  \includegraphics[width=\textwidth]{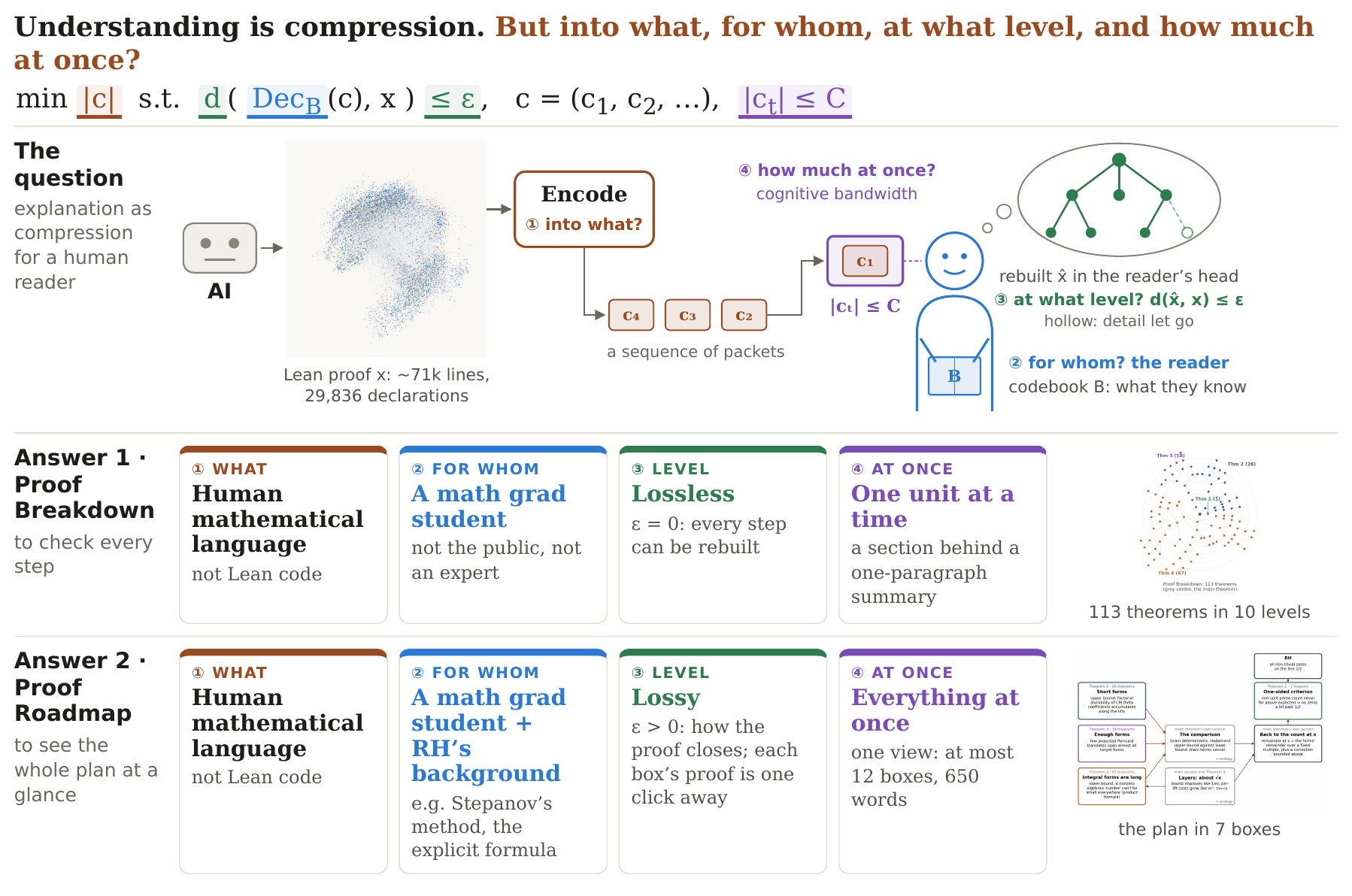}
  \caption{\textbf{Understanding is compression for a reader: four choices, answered twice, give two deliverables.} Row~1: understanding as compression for a human reader (Eq.~\ref{eq:rd}). An AI produced the Lean proof $x$; an explanation encodes it into pieces $c_t$, each within the reader's cognitive bandwidth $C$, and the reader, decoding with what they already know ($B$), rebuilds the proof up to a loss $\varepsilon$. This exposes four choices every explanation must make: into what representation, for whom, at what level, and how much at once. Rows~2--3: our two answers, two deliverables with two purposes: the \emph{Proof Breakdown}, to check every step, is lossless and read one unit at a time; the \emph{Proof Roadmap}, to see the whole plan at a glance, is lossy and read all at once, for a reader who also knows the usual background of RH.}
  \label{fig:framing}
\end{figure*}

\begin{figure*}[t]
  \centering
  \includegraphics[width=\textwidth]{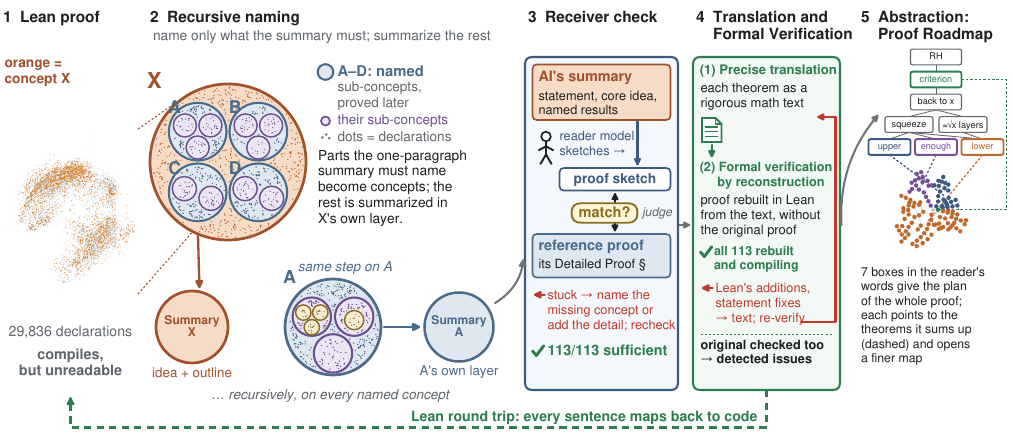}
  \caption{\textbf{Five steps take the proof from 29,836 Lean declarations to two deliverables.} \textbf{1}~The Lean proof: 29,836 declarations; orange: one
  concept $X$. \textbf{2}~Recursive naming: the results $X$'s one-paragraph summary must name become
  concepts ($A$--$D$), the rest stays in $X$'s own layer; the same step repeats on $A$. \textbf{3}~Receiver
  check: a reader model sketches the proof from the statement, the summary and the statements of the named
  results; a separate judge compares the sketch with the reference proof. \textbf{4}~Translation and
  verification: each theorem becomes a rigorous text, rebuilt in Lean from that text. \textbf{5}~Abstraction: 7 boxes in the reader's words give the plan of the whole proof; each points to the theorems it summarises (dashed, one colour per box) and opens a finer map.}
  \label{fig:concept}
\end{figure*}

\section{Introduction}
\label{sec:intro}

Levent Alpöge's Lean~4~\citep{lean4} proof of the Riemann Hypothesis, written with Claude, proves Mathlib's
statement \lean{RiemannHypothesis}~\citep{mathlib2020} using only the standard axioms. It is a breakthrough that a
kernel has checked, yet no person can read it: the dependency closure of its root holds 29,836 declarations and about
71k lines of code, written for a machine and ordered by files, not by the argument.

As AI produces more results that are correct but that people cannot read, preserving human understanding becomes a
goal in its own right: verification tells us that a result holds, not why it holds~\citep{openai2026understanding}.
This proof is an extreme test case.

We want mathematicians to grasp how this proof works, its key ideas and how they fit together, while still being
able to follow any step correctly when they need to. A line-by-line translation keeps every step but stays the size of
the code (our complete rendering has 835k words); a summary is short but cannot be checked. The proof has to be
compressed, in a way a person understands, without losing correctness.

Our starting point is that understanding is compression for a particular reader, an idea that communication theory,
the minimum description length principle, cognitive science and the philosophy of mathematics each approach from their
own side~\citep{shannon1948,shannon1959,weaver1949,rissanen1978,chater2003simplicity,miller1956,cowan2001,thurston1994,avigad2008}.
We write explanation as rate--distortion for a receiver:
\begin{equation}
\begin{aligned}
&\min\,|c|\quad\text{s.t.}\quad d\big(\mathrm{Dec}_B(c),\,x\big)\le\varepsilon,\\
&c=(c_1,c_2,\dots),\qquad |c_t|\le C,
\end{aligned}
\label{eq:rd}
\end{equation}
where $x$ is the proof, $c$ the explanation, $B$ what the reader already knows, $\varepsilon$ how much may be lost and
$C$ how much the reader takes in at once, their cognitive bandwidth. From this formulation we identify four choices that must be made before any
compression counts as an explanation (Fig.~\ref{fig:framing}, row~1): in what \emph{representation}, for which
\emph{reader}, at what \emph{abstraction level}, and with what \emph{(cognitive) bandwidth}. Training a language model sidesteps
the last three; explaining a proof cannot.

Our answers lead to two compressions of the proof, each giving one deliverable with its own purpose
(Fig.~\ref{fig:framing}, rows~2--3). The first, local and lossless, is the \emph{Proof Breakdown}, for checking every
step: the proof is cut into digestible units, each summed up in one paragraph and written out in full, and its
correctness is checked in Lean. The second, global and lossy, is built on the first: the \emph{Proof Roadmap}, for
seeing the whole plan at a glance, a few boxes that walk through the argument and link into the Breakdown.
Section~\ref{sec:method} describes how each is built and checked.

On the Lean proof of the Riemann Hypothesis, the Breakdown has 113 theorems in 10 levels; every summary suffices for a
model to rebuild its proof, and every theorem is rebuilt in Lean. The Roadmap has seven boxes, none saying more than
the theorems it links to, and an independent hand-written reading~\citep{holtz2026} has the same plan. Along the way,
the Lean check found 32 issues in the original's names and documentation, none of them a logical error
(\S\ref{sec:exp}).

Our contributions are: (1)~a formulation of explanation as compression for a reader, from which we identify the four
choices an explanation must make; (2)~two compressions that answer them, a local, lossless Proof Breakdown and a global,
lossy Proof Roadmap, with methods to build and check each; and (3)~a complete instance on the Lean proof of the Riemann
Hypothesis, with both deliverables released.

\vspace{-10pt}\section{Related work}
\label{sec:related}

\textbf{Formal-to-informal translation.} Herald~\citep{herald2025} translates Mathlib statements and
proofs with dependency-aware retrieval and back-translation; \citet{hattori2025} verbalise Lean proof steps
and summarise recursively along the proof; ProofNet~\citep{proofnet2023} and
FormL4~\citep{lu2024processdriven} pair formal and informal mathematics. These translate single
statements or proofs in the order and granularity of the source; we reorganise a whole development into a
hierarchy chosen for a reader.
\textbf{Back-translation and equivalence.} Autoformalization~\citep{wu2022autoformalization,leanworkbook2024}
needs to check that a formal statement means the informal one: FormalAlign~\citep{formalalign2025} learns an
alignment score, BEq~\citep{beq2025} checks equivalence neuro-symbolically, and \citet{li2024autoformalize}
rerank by symbolic equivalence. We close the loop with a Lean proof of equivalence.
\textbf{Decomposition.} DSP~\citep{dsp2023}, DeepSeek-Prover-V2~\citep{deepseekproverv2} and
ProofOptimizer~\citep{proofoptimizer2026} decompose or shorten proofs \emph{to prove}; we decompose \emph{to
be understood}.
\textbf{LLM judges} show position, verbosity and self-preference
biases~\citep{zheng2023judging,wang2024fair,panickssery2024}, and proof graders can inflate
scores~\citep{proofbench2025,qedbench2026}; we use judges for narrow decisions and calibrate them.

\section{Method}
\label{sec:method}

The object is a Lean development with root theorem \lean{riemannHypothesis :} \lean{RiemannHypothesis} (both names from
Mathlib: every zero of $\zeta$ other than the trivial zeros $-2(n+1)$ and the point $s=1$ has real part $1/2$) and its
dependency graph $G$, read off the compiled proof terms: 29,836 declarations and 505,133 edges in the root's closure. The
root depends only on \lean{propext}, \lean{Classical.choice} and \lean{Quot.sound}, and an independent kernel rechecks
the closure (Appendix~\ref{app:audit}). About 48k of the 71k project code lines (20,110 declarations) form a background
folder, \lean{Lib}; the rest, \lean{New}, is the project's own argument. As a paper cites the literature, we cite
\lean{Lib} and explain \lean{New}.

\subsection{Our answers to the four choices}
\label{sec:setup}
\label{sec:bprime}

We answer the four choices of Eq.~\ref{eq:rd} twice, once for each deliverable; in Eq.~\ref{eq:rd}, $\mathrm{Dec}_B$ is how the reader reads, with what they already know.

\textbf{Proof Breakdown, to check every step.} (1)~\emph{Representation}: human mathematical language, not Lean code.
(2)~\emph{Reader}: we set the reader to be a mathematics graduate student who has just passed qualifying exams and reads
only mathematics---not the general public, to whom such a proof cannot be explained, and not an expert in the field, who
would need too little explained; $B$ is what this reader knows. In our tests, AI models play this reader. (3)~\emph{Level}: lossless ($\varepsilon=0$): a unit is \emph{lossless for this reader}
if, given its statement, its summary and the statements of the results the summary names, the reader can rebuild its
proof. (4)~\emph{Bandwidth}: one unit at a time; a unit's own layer holds about a section of a paper, and its summary,
the piece taken in at once, is one paragraph of at most about 200 words.

\textbf{Proof Roadmap, to see the whole plan at a glance.} (1)~\emph{Representation}: the same human mathematical
language. (2)~\emph{Reader}: the same graduate student with the usual background for RH---what anyone working on the
problem knows and the proof uses: Stepanov's method, Liouville's principle, the explicit formula, Landau's theorem,
theta lifts. A \emph{Background} section states these before the roadmap, together with the author's own account, so
that in Eq.~\ref{eq:rd} the codebook $B$ is extended to $B'$ before coding. (3)~\emph{Level}: lossy ($\varepsilon>0$):
the roadmap keeps how the proof closes, and how each box is proved is one click away, in the Breakdown. It is the
coarse first layer of a \emph{successive-refinement} code~\citep{equitz1991successive}: useful on its own, refined and
never rewritten by finer layers. (4)~\emph{Bandwidth}: everything at once---at most 12 boxes and 650 words per view,
each box showing a name and a one-line headline, with the full text a click away; a theorem box opens a finer view of
the same form.

These answers set what each deliverable must achieve. The Breakdown needs few, meaningful units, concise summaries,
and a text that is correct and complete; the Roadmap must be a correct coarsening of the Breakdown and a plan the reader
can grasp. Sections~\ref{sec:breakdown} and~\ref{sec:roadmap} build each deliverable and say how each requirement is
checked; Table~\ref{tab:req} in \S\ref{sec:evid} gathers the results.

\subsection{The Proof Breakdown}
\label{sec:breakdown}

\subsubsection{Recursive naming: finding few, meaningful units with concise summaries}
\label{sec:units}

No reader, human or model, can take in 29,836 declarations at once, so the proof must be cut into units a reader can hold. The units are not given: the Lean files are split for the convenience of the code, not along the argument. How do we find them? A higher abstraction level usually hides information; we instead
let the summary \emph{refer} to what it leaves out by a name, a door that can be opened (Fig.~\ref{fig:concept},
panel~2). Starting from the top statement, we write the current unit's summary under two opposing pressures: a
short summary (at most about 200 words, the bandwidth $C$) and rich content (enough for a section). Deciding what
to explain here and what to fold into a name cuts the boundary between a unit and its dependencies; the names are
the candidates for the next units, and opening them level by level the hierarchy forms by itself. A name is a new
word in the reader's codebook, whose meaning is what it refers to; here every door is opened, down to what the
reader already knows.

\textbf{Units and the naming test.} A \emph{concept unit} is a result together with the idea that makes it hold;
its own layer is one section and its sub-units are subsections, nested to any depth. Each unit records its Lean
theorem, a short and a precise statement, a summary (its \emph{core idea}) and its role in the parent. At each
unit, a splitter reads the theorem's region through the map (\S\ref{sec:map}) and writes the summary. A result
becomes a sub-unit exactly when the summary \emph{must name it} and its content fills a section; results an expert
sees at a glance go to a theorem library (proved in an appendix), declarations needed only for formalisation to
bookkeeping, definitions to a definition library. For example, the summary of Theorem~4 (``integral forms are
long'') names four results, which become sub-units; its other 109 direct dependencies go to the libraries,
bookkeeping or Mathlib. A lead writer reviews each plan and can return it.

\textbf{Granularity, corrected after writing.} A section is a named intermediate result whose proof is a genuine
argument; not a one-line step, a textbook derivation, or an \emph{assembly layer} that only chains results. After
the units are written, two blind judges decide whether each layer is section-sized; when both agree, a thin unit
is merged into its parent, a thin intermediate layer flattened, a section-sized appendix lemma promoted to a unit,
or a wrapper swapped for the lemma that holds the depth (Appendix~\ref{app:method}).

\subsubsection{Ownership from the dominator tree: nothing dropped, less to navigate}
\label{sec:map}

An agent cannot sift 30k raw declarations at every step. A program computes the dominator tree of
$G$~\citep{lengauer1979}: for each result, the declarations that exist only to serve it form a private region
that touches the rest of the proof only through the result itself---a Markov blanket~\citep{pearl1988} with a
single exit (Fig.~\ref{fig:concept}, panel~1--2). From a region's exit, the statement it hands out, the agent can
tell what the code behind it does and decide whether to go in. Single-child chains are merged and the navigation
view offers at most 15 options per level; on 10,000 random pairs a lookup inspects 7,388 candidates in the raw graph
but 116 in the map ($\approx$64$\times$ fewer).

\textbf{Coverage by ownership.} Naming decides what is said; ownership ensures nothing is silently left out. Per
unit, a program checks that every direct dependency of its theorem has exactly one destination (sub-unit, existing
unit, theorem or definition library, bookkeeping, Mathlib, or a wrapper checked recursively), and rejects tables
with missing rows, duplicates, or sub-units that do not dominate their dependency (Appendix~\ref{app:coverage}).
Globally, each declaration goes to its nearest dominator that is a unit or a library entry: 74.5\% of the closure's
lines fall in units' own layers, 25.3\% in the theorem library and bookkeeping, 0.2\% in three results cited as
known, and none is unassigned.

\subsubsection{Receiver check: summaries concise yet lossless}
\label{sec:suff}

Names and coverage can look right and still miss a key step, so we let the reader try. \emph{During splitting}, a
preliminary prover playing the reader gets only prose (the plan and the sub-units' statements) and writes out the
proof; a structural gap sends the plan back to be re-split. \emph{On the final text}, a summary sufficiency test
runs in a fresh, read-only session: the reader sees only the theorem's precise statement, its summary, and the
precise statements of its child units and of the named results the summary cites---no proof, no outline---and
sketches the proof; a separate judge reads the frozen sketch against the \emph{reference proof}, the unit's section
of the Detailed Proof, and rates it sufficient, partial or insufficient. Where the judge finds a gap, the summary
is revised under the 200-word cap and retested.

\subsubsection{Precision through Lean: a correct text}
\label{sec:lean}

A fluent text can still be wrong, and a summary that suffices for a reader does not show that the statements are exact. Lean settles both. \textbf{Translation.} A lead writer turns each unit into a complete proof in mathematical language, following the
original's route: every step written out, constructions defined in place, and an appendix with the statement and
proof of every project result the unit cites (level 1, a \emph{lemma}; level 2, worth naming, a
\emph{proposition}); literature and Mathlib results are cited.

\textbf{Back-translation and rebuild.} A back-translator reads the precise prose statement and the Lean names of
the objects it mentions and writes one Lean proposition, which is proved equivalent to the original statement. A
Lean prover is given the paper and the statements of the results it cites, and rebuilds the proof. Isolation is
enforced in code: a read-only sandbox outside the corpus, no shell or web access, navigation commands that refuse
to print a proof, and a whitelist on every compiled rebuild that rejects the target, its private helpers and
anything depending on it. The prover writes out what the text left implicit, and the text is updated, with changed
statements re-verified. A unit passes when it compiles with no \lean{sorry}, standard axioms only, and an
equivalence proof for its statement. Lean thus checks that our statements are precise and our proofs complete; the
correctness of the result rests on the original proof and Lean's kernel, not on us.

\textbf{Two sides.} The prover records errors in \emph{our} text (fixed) separately from issues on the
\emph{original} side, which is kernel-checked and so has no logical gaps: names, docstrings or conventions that
say something other than what is proved, and redundant hypotheses. Blind judges classify every record by side and
by whether the proof depends on the difference (\emph{load-bearing}).

\subsection{The Proof Roadmap}
\label{sec:roadmap}

The Breakdown serves checking; seeing the whole plan needs a lossy, global layer. The top two levels of the tree are
not that plan: the Stepanov-type auxiliary polynomial sits at depth 7, the checks that fix the number of lifts at
depths 2--3, and 45 of the 55 key units at depths 4--9.

\subsubsection{One principle in three parts}
\label{sec:principle}
\label{sec:refine}

(1)~\emph{Close the loop of the proof.} Read box by box, the argument must reach RH with no gap. At the root of our
roadmap, three inputs---short forms, which give an upper bound; enough forms, which nearly fill the space; and integral
forms are long, which give a lower bound---meet in one comparison of the same quantity. The comparison bounds how far a
count of primes at a point $x$ exceeds its expected value; going back to that count gives exactly what the one-sided
criterion needs to rule out zeros to the right of $1/2$, and that is RH. Every arrow says what passes along it, no box claims more than the theorems it links to, and how each box is proved lives in the Breakdown (checked as in \S\ref{sec:rmcheck}).

(2)~\emph{Explain the steps of the proof a reader could not guess.} A graduate student who knows the background would
expect a comparison of an upper and a lower bound, but not what makes it work here. Two steps carry the surprise: the
factorial divisibility of the theta coefficients adds up along the chain of lifts, one more share per lift, so the upper
bound gets better as the chain gets longer; and the cost of each lift grows like the square of the chain's length, which
stops the chain near $\sqrt{x}$ lifts and so fixes the exponent $1/2$. These two steps get the roadmap's sentences;
routine steps, such as going back from the forms to the count at $x$, get a few words. This is about the proof---which
of its steps no one would predict---not about sharing out words.

(3)~\emph{Use analogies the reader knows.} Each new mechanism is linked to a method the reader already holds, and is
marked as an analogy, never stated as a claim. In Stepanov's method an auxiliary function vanishes to high order at
every point being counted; in this proof each lift makes the forms divisible by higher powers of the primes. The
roadmap says ``as in Stepanov's method'' next to that box and keeps the claim itself to what the theorems prove.

A proof plan is an old
notion~\citep{polya1945,leron1983,lamport1995,bundy1988,hamami2021plans}; the information
bottleneck~\citep{tishby2000ib}, causal abstraction~\citep{rubenstein2017causal,beckers2019abstracting,geiger2021causal},
macrostructure~\citep{vandijk1983strategies} and advance organizers~\citep{ausubel1960advance} suggest the same shape,
as analogies only.

\subsubsection{Checking the roadmap: a correct coarsening}
\label{sec:rmcheck}

The roadmap is lossy: it gives the plan, not how each step is proved. Lossy does not mean free to be wrong. Its correctness rests on the Breakdown: every box links to the theorems it summarises and may say no more than they prove, and how each is proved is left to the Breakdown, whose every theorem is rebuilt in Lean. Three checks, none by the writer, test this. (a)~\emph{Sentence by sentence}: a separate model (GPT-6.2 Sol, read-only, with
shell access to the cards) opens the card each sentence cites and rates every claim, headline, glossary definition
and edge of all five views \emph{supported}, \emph{loose} (right but missing a qualifier) or \emph{wrong} (false or
stronger than the card); wrong items are fixed and the views checked again. Loose items are not errors: a qualifier a mathematician would add is the kind of detail a lossy layer may drop, and it is one click away in the linked theorem. (b)~\emph{Closure}: the argument of each view is re-derived box by box in a written derivation, with the boxes as black boxes, and the same model checks it. (c)~\emph{Correspondence}: a program checks that every
theorem of the Breakdown is assigned to exactly one root box and one box of that box's finer view, along its branch
of the tree.

\subsubsection{Plan views: the same form for every layer}
\label{sec:planview}

The roadmap's form is also used locally. Every card of the Breakdown shows a \emph{plan view} of the theorem's own layer: its intermediate targets and its child theorems, arranged by the role each plays (target, step, closing step) and linked by what each supplies to the next (Fig.~\ref{fig:shot-deep}). The 113 plan views (1,194 boxes) were
written by an earlier set of rules (the layer's goal, its intermediate targets, its children by role), not by the
principle of \S\ref{sec:principle}; each was revised against a fidelity check for up to three rounds (check GPT-6.2
Sol, revision Claude Opus), then rewritten once for plain labels and argument order, keeping a version only when the
check found no new wrong item.

\subsection{Deliverables}
\label{sec:deliv}

(1)~The \emph{Proof Roadmap} on a page that opens with the Background and gives one paragraph per root box.
(2)~The \emph{Proof Breakdown}: one node per theorem, labelled by its role. A card shows a plan view of the
theorem's own layer; a key theorem's card opens with a paragraph \emph{in plain words} (what it does, the obstacle,
the idea and why it works; \S\ref{sec:exp-plain}), then \emph{why} its parent needs it and its statement, with the
\emph{crux}, a longer explanation and the summary folded below; every fact on a card must be supported by the text.
(3)~\emph{Full Proof}: a journal-style paper (164 pages) whose detail is set by tier (55 key, 54 technical, 4
routine theorems), each section expanding into (4)~the \emph{Detailed Proof in Human Language}: one section per
theorem, with lemmas, propositions and definitions in appendices (835k words). (5)~A \emph{Lean library by
theorems} and the \emph{rebuilt Lean proofs}. (6)~The \emph{detected issues} in the original. Fig.~\ref{fig:cloud}
shows the tree and one node; models per role are in Appendix~\ref{app:method}.

\section{Results}
\label{sec:exp}
\label{sec:evid}

\subsection{Two deliverables}
\label{sec:exp-deliv}

The two deliverables for the Lean proof of RH are shown in Fig.~\ref{fig:framing}, rows 2--3; their parts are listed in
\S\ref{sec:deliv}. The \emph{Proof Breakdown} has 113 theorems at depths 0--9, with 179 propositions, 713 lemmas, 867 cited results and 1,363 definitions: 29,836 declarations become 113
theorems ($\approx$264:1). The \emph{Proof Roadmap} has a root of 7 boxes and 650 words and four finer views of
5--7 boxes and 496--649 words. Its plan, in one line: an upper and a lower bound on the same family of forms, whose
main terms cancel, with the number of lifts near $\sqrt{x}$ fixing the exponent $1/2$
(Fig.~\ref{fig:roadmap}, Appendix~\ref{app:roadmapfig}). Scale and cost are in Appendix~\ref{app:scale}.

\subsection{Every requirement is checked}
\label{sec:exp-req}

Table~\ref{tab:req} gives, for each requirement, how it is secured and checked and the result. Every check is done by a program, by Lean, or by a model other than the writer (judges calibrated in Appendix~\ref{app:judge}).

\begin{table*}[t]
\centering\footnotesize
\caption{\textbf{Every requirement of both deliverables is checked, not assumed, and holds on the Lean proof of RH.}
Upper block: the Proof Breakdown, local and lossless, for checking every step (the last row covers the plan views on its
cards); lower block: the Proof Roadmap, global and lossy, for seeing the whole plan at a glance. \emph{Loose}: right, but
missing a qualifier a mathematician would want.}
\label{tab:req}
\setlength{\tabcolsep}{4pt}
\begin{tabular}{@{}>{\raggedright\arraybackslash}p{0.115\textwidth}>{\raggedright\arraybackslash}p{0.2\textwidth}>{\raggedright\arraybackslash}p{0.35\textwidth}>{\raggedright\arraybackslash}p{0.27\textwidth}@{}}
\toprule
Requirement & What it means & How it is secured and checked & Result on the Lean proof of RH \\
\midrule
\multicolumn{4}{@{}l}{\emph{Proof Breakdown: local, lossless, to check every step}} \\
Few, meaningful units & each unit is an idea worth a name and a section & recursive naming; two blind judges decide whether each layer is section-sized (\S\ref{sec:units}) & 29,836 declarations $\to$ 113 theorems; judges agree on 95.7\% ($\kappa=0.90$) \\
Concise summaries & one paragraph per unit is enough to rebuild its proof & 200-word cap; a reader model sketches each proof from its summary and a judge compares the sketch with the reference proof (\S\ref{sec:suff}) & 113 of 113 sufficient; 866 of 886 propositions and lemmas \\
Correct & what we write is what Lean proves & a prover that never saw the original rebuilds each theorem in Lean from its detailed written proof; statements and definitions proved equivalent (\S\ref{sec:lean}) & 113 of 113 rebuilt; all statements and 1,320 definitions match \\
Complete & nothing of the proof is dropped & ownership from the dominator tree; a program checks that every declaration has one owner (\S\ref{sec:map}) & 0 unassigned \\
Plan views & each card's plan of its own layer is true to the card & a separate model checks boxes, edges and argument order on 20 cards stratified by depth, then on a fresh 20 (\S\ref{sec:planview}) & 254 of 270 edges supported (94\%), 0 wrong, order flagged in 4; fresh: 236 of 261 (90\%), 2 wrong, order flagged in 8 \\
\midrule
\multicolumn{4}{@{}l}{\emph{Proof Roadmap: global, lossy, to see the whole plan at a glance}} \\
Correct coarsening & no box says more than the theorems it links to; the argument closes box by box & a separate model reads the linked theorems and checks every sentence; the argument re-derived box by box (\S\ref{sec:rmcheck}) & 168 items: 0 wrong, 57 loose (a qualifier dropped, as a lossy layer allows); all 5 views close \\
Graspable plan & the whole plan in a few boxes, in the reader's words & writing rules: at most 12 boxes and 650 words, the reader's words, unguessable steps explained (\S\ref{sec:principle}); cross-checked against independent derivations (\S\ref{sec:validate}) & 7 boxes, 650 words; two blind generators and an independent hand-written reading find the same plan; not yet tested with people \\
\bottomrule
\end{tabular}
\end{table*}

\subsection{The Proof Breakdown}
\label{sec:exp-gran}
\label{sec:exp-summary}
\label{sec:exp-faith}
\label{sec:exp-nav}

The units have the size we aimed for: a unit's own layer stays at a median of 2,392--4,660 words at depths 2--9, while
its subtree grows from 3,034 words at depth 8 to 394,428 at the root; a judge from another model family agrees with the
two blind judges ($\kappa=0.84$, $0.87$; Appendix~\ref{app:judge}). Human size and formal size are different axes:
paper words and rebuilt Lean lines correlate only with log--log $r=0.61$ (Appendix~\ref{app:asym}). The summaries have
a median of 131 words. Our texts were terse: the prover added 578 Lean details and 235 missing mathematical steps and
proposed 91 corrections, none touching a summary or a crux, and its rebuilds share no line with the original proofs
beyond abbreviations (Appendix~\ref{app:more}). Ownership also keeps the work small: agents opened a median of 41.5
declarations per unit, about 10\% of its region (Appendix~\ref{app:nav}). The revisions of the plan views took wrong edges on the first sample from 23 of 160 to 0 of 270.

\subsection{The Proof Roadmap}
\label{sec:exp-roadmap}

The sentence check found real errors before it found none. Its first pass (GPT-6.2 Sol, read-only, opening the cited
theorems with 10--44 shell commands per view) rated 10 of 163 items wrong: a reversed direction in the step back to $x$,
a rescaling in the wrong direction, dropped error terms. Each fresh pass after a round of fixes still found a few (6, 3,
4, 3, 1, 2), mostly a missing qualifier that changes the claim, until the latest pass of every view found none. The
first closure check found gaps in four views; adding five edges and correcting those texts closed them.

\subsection{What the Lean round trip found in the original}
\label{sec:exp-audit}

The method also audits the original, by design: a prover that never saw the original rebuilds each theorem from our text alone, so every place where the code disagrees with its names, its documentation or our reading of it is flagged. Rebuilding every theorem in Lean from its detailed written proof produced 532
problem records: 424 were in our own transcription and were fixed, 74 are documented conventions, and \textbf{32 are
issues in the original} (names, boundary values, docstrings, redundant or hidden hypotheses); in 6 the proof depends on the difference, and none is a logical error (Table~\ref{tab:problems}, Appendix~\ref{app:issues}). For example, \lean{StablyUnram} reads as an unramifiedness condition but states that a field contains a primitive 5040th root of unity, and \lean{differentExp} is $v_p(e)+1$, not the different exponent its name suggests, while a later step needs it to be at most~1.

\section{Validating the method}
\label{sec:validate}

If a plan is really the proof's own, then whoever looks for it, by whatever means, should find the same one. We
cross-check the roadmap against two independent derivations, and both give the same plan.

\subsection{A different generator}
\label{sec:exp-generators}

One generator was given our earlier
selection rules (target chain, inputs, closing step, contracted ``via'' edges), the other only the principle; blind to
each other, both find the one-sided criterion, the reduction to the count at $x$, three inputs meeting in one
comparison, and the number of lifts near $\sqrt{x}$. And every rerun without the author's own account still recovers
the mechanism; only the known method used to frame the whole proof follows the background $B'$---Stepanov's method with
the author's account, Chebyshev's $n!$ from a neutral literature survey (Table~\ref{tab:bg}).

\subsection{An independent human reading}
\label{sec:exp-holtz}

\citet{holtz2026} derives RH from the same Lean proof by hand in six pages, independently of us. Drawn as a
roadmap, her note has the plan of our root: an upper and a lower bound on one quantity are compared, taken back to the
prime count at $x$, and turned into RH by a one-sided criterion. Every step she states has the role and direction of
dependency of a box of ours, and none conflicts (Table~\ref{tab:holtz}). The differences are of four kinds, none a
disagreement about what the proof does. Some steps are the same. Some reach the same point by her own route, not the
Lean proof's: an averaged criterion, which our pointwise Theorem~1 implies, and a selected subspace of any rank, which
is why she needs no counterpart of Theorem~3. Some are stated without derivation: the number of lifts near $\sqrt{x}$,
whose reason our \emph{Layers} box gives, and the two bounds, taken from her supplement. One is left open: her
estimate (A) is, in a stronger pointwise form for the Lean construction, Theorem~4, the largest
branch (67 of 113 theorems). Without her supplement, this matches roles, not definitions
(Appendix~\ref{app:holtz}).

\section{Conclusion}
\label{sec:concl}

Explaining a machine proof faithfully means compressing it for a reader without losing correctness. Our four questions give two deliverables: the Proof Breakdown, lossless and rebuilt in Lean, to check every step, and the Proof Roadmap, lossy, to see the whole plan at a glance.

Nothing in the method is specific to the Riemann Hypothesis or to mathematics. Wherever a machine produces an object
too large or too foreign for a person to take in, such as a formal proof, a large codebase, a scientific discovery
or the reasoning of a model, the same four questions apply: fix the language and the reader, cut the object into units its own explanation needs, keep one lossless version to check every step and one lossy version to see the whole, and check both against the object itself. As AI produces more results that are correct but that no one can
read, this gives a general way of preserving human understanding: turning those results into knowledge people can hold, and a step towards AI that can explain
itself to the people who work with it.

\bibliography{refs_v32}
\bibliographystyle{icml2027}

\newpage
\appendix\sloppy

\section{Scale and cost}
\label{app:scale}
\begin{table}[!htbp]
\centering\small
\caption{\textbf{The instance in numbers: what was produced, and what the run cost.} Scale of the instance and recorded cost. Codex tokens are summed per session from the call
journals (they are cumulative within a session); costs not in the table were not recorded.}
\label{tab:scale}
\setlength{\tabcolsep}{3pt}
\begin{tabular}{@{}ll@{}}
\toprule
Lean lines / declarations (whole development) & $\approx$113k / 41,089 \\
Root closure & 29,836 declarations, 505,133 edges \\
Theorems / depth & 113, depths 0--9 \\
Propositions / lemmas / cited results / definitions & 179 / 713 / 867 / 1,363 \\
Detailed Proof (words) & 384,024 main text; 835,625 in all \\
Full Proof & 164 pages; tiers: 55 key, 54 technical, 4 routine \\
Lead writer, per unit & $\approx$580k input, 56k output tokens \\
Model calls, all roles & 6,781 (Lean prover 3,317) \\
Lean-prover tokens & 568M input (513M cached), 9.0M output \\
Lean stage, wall clock & $\approx$71\,h \\
Kernel recheck & nanoda 4.5\,h, leanchecker 3.1\,h \\
Cards / checks / explanation text & \$83 / \$69 / \$53 \\
\bottomrule
\end{tabular}
\end{table}

\section{Method details: steps, inputs, outputs and models}
\label{app:method}
\begin{figure}[!htbp]
  \centering
  \includegraphics[width=0.85\linewidth]{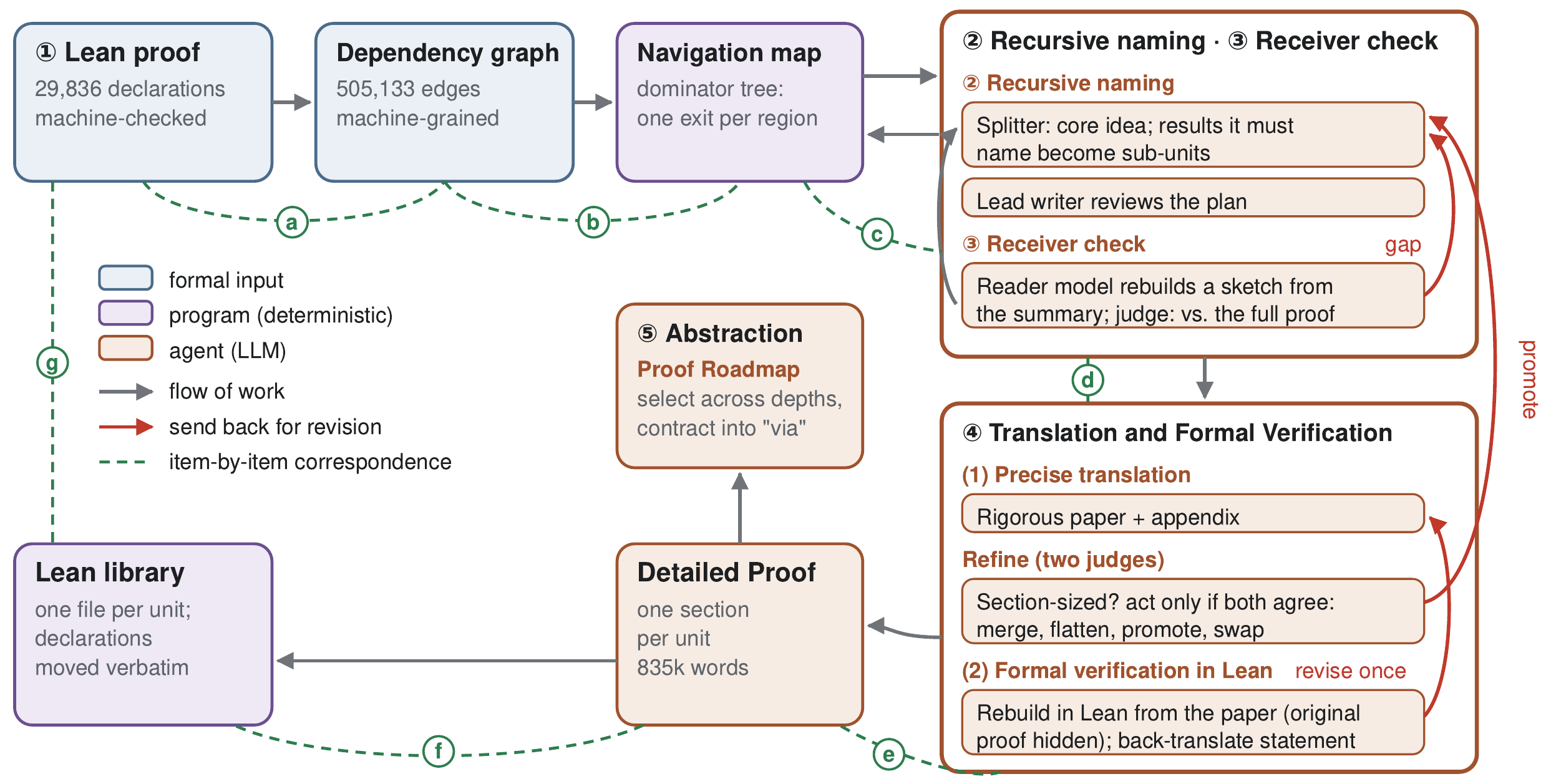}
  \caption{\textbf{Every step of the pipeline, with the loops that send work back.} \emph{Grey}: flow of work (navigation map; \circled{2} recursive naming and
  \circled{3} receiver check, repeated per sub-unit; \circled{4} translation and verification in Lean;
  \circled{5} abstraction into the Proof Roadmap). \emph{Red}: returns (gap $\to$ re-split; Lean additions $\to$
  revision; promoted lemma $\to$ new unit). \emph{Green}: item-by-item correspondences (a--g).}
  \label{fig:teaser}
\end{figure}
\begin{table}[!htbp]
\centering\footnotesize
\caption{\textbf{Each step of the pipeline has fixed inputs and outputs and is done by a named model or a program.}}
\label{tab:steps}
\begin{tabular}{@{}p{0.15\linewidth}p{0.27\linewidth}p{0.28\linewidth}p{0.2\linewidth}@{}}
\toprule
Step & Input & Output & Done by \\
\midrule
Navigation map & dependency graph & dominator tree; regions with one exit; $\le$15 options per level & program \\
Recursive naming & unit statement; its region via the map & summary (core idea), named sub-units, coverage table, outline & splitter: Claude Opus 5.5 \\
Plan review & plan & accept or return & lead writer: Claude Opus 5.5 \\
Coverage check & coverage table & accept or reject & program \\
Preliminary prover & plan and sub-unit statements (prose only) & proof draft; structural and detail gaps & Claude Sonnet 5.5 \\
Translation & plan; region & rigorous paper with appendix (levels 0/1/2) & lead writer: Claude Opus 5.5 \\
Refine & written papers & merge, flatten, promote, swap (both judges agree) & Claude Opus 5.5 and Sonnet 5.5 \\
Back-translation & precise statement; Lean names of mentioned objects & Lean proposition; equivalence proof & gpt-6.2-sol (Codex) \\
Lean rebuild & paper; statements of cited results & Lean proof; additions; issue records & gpt-6.2-sol (Codex) \\
Summary sufficiency & statement, summary, statements of named results & sketch; verdict; revised summary & GPT-6.2 Sol (reader medium, judge and editor high) \\
Issue classification & issue records with source & side; load-bearing; kind & Opus 5.5 and Sonnet 5.5; kinds: Opus 5.5 and gpt-6.2-sol \\
Cards & final papers & statement, why, how, crux & Claude Opus 5.5 (cards); gpt-6.2-sol (why, how, crux) \\
Full Proof & Detailed Proof sections; tier per theorem & journal-style paper, referee loop (110 of 113 accepted) & gpt-6.2-sol (Codex) \\
Lean library by theorems & map; units & one file per unit, declarations verbatim & program \\
\bottomrule
\end{tabular}
\end{table}

\textbf{Dynamic context.} The receiver knows two layers: an implicit background (what a mathematics
graduate student knows) and an explicit context (the concepts named so far). Once a sub-unit is named, the
parent uses it as a stated result and does not re-explain it, so compression applies only to the parent's
residual own layer.

\textbf{Refine.} Splitting can only predict; after transcription it is visible where a cut was too thin or
in the wrong place. Two judges (different models, fresh sessions, blind to the current label) first write
their own core idea of a layer, then choose one of four verdicts (unit, named lemma, appendix, definitional
condition) and estimate how many words a clear explanation needs. The tree changes only when both agree:
\emph{merge} (a thin leaf folds into its parent as a named lemma with its proof), \emph{flatten} (a thin
intermediate layer is removed and its children move up), \emph{promote} (a section-sized appendix lemma
becomes a unit), \emph{swap} (when the depth sits in one lemma, that lemma becomes the unit and the wrapper is
merged). Operations run bottom-up and are logged.

\textbf{Prompts.} All role prompts are files in the method repository (written in Chinese, the working
language of the run): \texttt{prompts/splitter.md}, \texttt{plan\_review.md}, \texttt{editor.md},
\texttt{prover.md}, \texttt{verifier.md}, \texttt{claim.md}, \texttt{refine\_judge.md},
\texttt{lean\_prover.md}; the back-translator (\texttt{BACK}) and the Lean-prover addendum are in
\texttt{py/model\_client.py}; the summary reader, judge and editor in \texttt{split\_apply15/loop.py}. Each call
appends the role's JSON output schema and the navigation commands it may use. The isolation of the two Lean
roles is code, not prompt: the allowed navigation commands per role (\texttt{LIMITED\_NAV}), the read-only
Codex sandbox with shell and web search disabled (\texttt{py/model\_client.py}), the refusal of
\texttt{proof} (\texttt{py/nav.py}), and the whitelist applied to every compiled rebuild
(\texttt{py/lean\_verify.py}).

\section{Reproducibility}
\label{app:repro}
The navigation map, coverage check, dominator attribution and tree statistics are deterministic programs.
The method code, prompts and schemas are in the method repository,
\url{https://github.com/JosephZZ/Lean-Proofs-To-Math}; the Proof Breakdown (the tree of theorems), papers,
Detailed Proof, Full Proof, Proof Roadmap and the unit$\leftrightarrow$Lean correspondence table are in the
product repository, \url{https://github.com/JosephZZ/Understanding-the-Riemann-Hypothesis-Proof}.

\section{Navigation map and navigation usage}
\label{app:nav}
The dominator tree is computed on the dependency graph of the root's closure~\citep{lengauer1979}. Each
dominator block has a single exit, the result it serves; single-child chains are merged; the navigation view
has a mean depth of about 10 (maximum 22) with at most 15 options per level. Units, once established, are
pinned as forced exits and only the affected part is re-clustered. Lookups: on 10,000 random pairs, finding
one declaration from another inspects 7,388 candidates in the raw graph and 116 in the map ($\approx$64$\times$);
from the root, 1,259 and 82 ($\approx$15$\times$).

\textbf{Usage.} We counted the distinct declarations each unit's agents named in navigation commands (live
runs, 112 units with logs). Medians over units (10th / 50th / 90th percentile): a unit's own region has
17 / 41 / 167 declarations; all roles together opened 16 / 41.5 / 70; the share of the own region opened is
0.044 / 0.11 / 0.22, of the dominator subtree 0.028 / 0.081 / 0.18. The splitter opened a median of 17, the
writer 33.5. By depth (medians), the subtree has 889.5 declarations at depths 0--2 and 34.5 at depths 7 and
below, while the number opened stays between about 30 and 60; the share of the subtree opened is 0.024 at
depths 0--2, 0.066 at 3--4, 0.085 at 5--6 and 0.11 below. About a fifth of the opened declarations lie inside
the unit's subtree; the rest are definitions, shared lemmas and other units.

\section{Coverage table and program checks}
\label{app:coverage}
\begin{figure}[!htbp]
  \centering
  \includegraphics[width=0.8\linewidth]{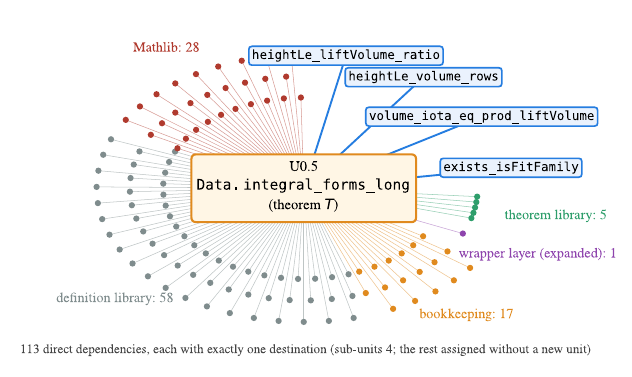}
  \caption{\textbf{Every direct dependency of a theorem gets exactly one destination; Theorem~4 as an example.} Coverage of one unit (Theorem 4), from its accepted coverage table: the 113 direct dependencies
  of its theorem, one dot per dependency, grouped by destination. The four sub-unit theorems are the results
  its summary named in the accepted table (one of them was later merged back as a named lemma by refine); the other 109 are assigned without a new unit, and the one wrapper layer is expanded and
  its own dependencies checked recursively.}
  \label{fig:blanket}
\end{figure}
Each row of a unit's coverage table assigns one direct dependency of the unit's theorem to one destination:
sub-unit, existing unit, theorem library (with a one-sentence prose statement), definition library,
bookkeeping (a category word only), Mathlib, or wrapper layer (\texttt{shell}). A table is a JSON object with
\texttt{rows}, \texttt{errors} and \texttt{notes}; each row is \texttt{\{name, destination[, target][,
status][, automatic]\}}. Mathlib dependencies and project definitions without a row are added
automatically; theorem-library rows whose own code exceeds 3,000 lines are flagged for review.
\textbf{Checks (each failure rejects the table).} Children: no duplicates; each resolves to a theorem inside the
strict dependency closure of the unit's theorem. Rows: no unexpected or duplicate dependency; valid
destination; a project definition goes to the definition library (or a shell), and only definitions go
there; \texttt{mathlib} only for Mathlib declarations, \texttt{shell} only for project ones; a declared child
or existing unit is assigned to itself; unit targets must be declared and must equal the dependency; the
unit's own theorem is never a destination; a dependency that reaches a used unit through a nonempty path must
be a shell, and shells are expanded recursively. Completeness: every direct dependency (after shell expansion)
has exactly one row. The final attribution (74.5\% / 25.3\% / 0.2\% / 0 of the closure's lines) is
\texttt{py/coverage\_progress.py} run on the final store.

\section{Judge calibration}
\label{app:judge}
\begin{figure}[!htbp]
  \centering
  \includegraphics[width=0.85\linewidth]{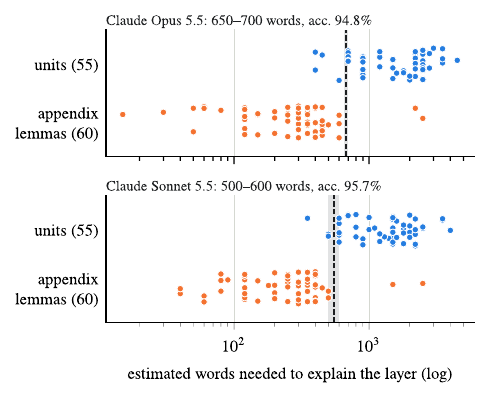}
  \caption{\textbf{The judges' own word estimates separate section-sized units from appendix lemmas.} Judges' estimates of the words needed to explain a layer, for the 55 known units and the 60
  appendix lemmas of the calibration set. The shaded band is the range of thresholds achieving the stated
  accuracy; the dashed line its midpoint.}
  \label{fig:judge}
\end{figure}

The calibration set has 115 items with known labels: 55 existing leaf units (positive) and 60 appendix
lemmas (negative), 30 of them the largest by code. Two blind judges (Claude Opus 5.5, Claude Sonnet 5.5; fresh
sessions, no access to the current label) agree on unit vs.\ not-unit in 95.7\% of items (Cohen's
$\kappa=0.903$) and on the four-way verdict in 83.5\% ($\kappa=0.764$). Against the labels, precision for
``unit'' is 0.94 (Opus) and 0.95 (Sonnet), recall 0.62 and 0.71; low recall concentrates on existing units
whose own layer is only assembly, exactly the units refine later merges, so the labels themselves are
suspect. A cross-family judge (gpt-6.2-sol via Codex) on all 115 items agrees with the two ($\kappa=0.84$ and
$0.87$; held-out accuracy $\approx$0.93). Thresholding Opus's length estimate at 650--700 words gives 94.8\%
accuracy, Sonnet's at 500--600 words 95.7\% (Fig.~\ref{fig:judge}).
\begin{table}[!htbp]
\centering\small
\caption{\textbf{Blind judges' verdicts agree with the known labels of the calibration set.} Four-way verdicts vs.\ labels on the 115-item calibration set.}
\resizebox{\linewidth}{!}{\begin{tabular}{@{}lcccc|cccc@{}}
\toprule
 & \multicolumn{4}{c|}{Claude Opus 5.5} & \multicolumn{4}{c}{Claude Sonnet 5.5}\\
label & unit & named lemma & appendix & definition & unit & named lemma & appendix & definition\\
\midrule
unit (55) & 34 & 19 & 2 & 0 & 39 & 15 & 1 & 0\\
appendix lemma (60) & 2 & 16 & 35 & 7 & 2 & 24 & 28 & 6\\
\bottomrule
\end{tabular}}
\end{table}

\section{Human size versus formal size}
\label{app:asym}
\begin{figure}[!htbp]
  \centering
  \includegraphics[width=0.95\linewidth]{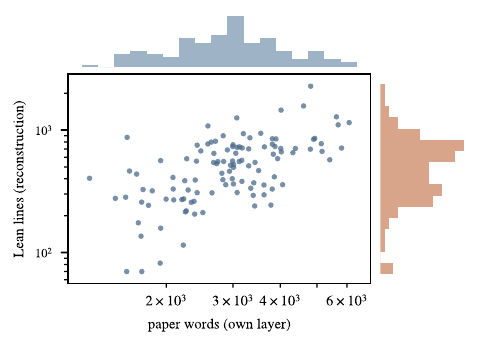}
  \caption{\textbf{Human size and formal size are different axes: paper words stay in a narrow band, Lean lines spread.} Paper words (own layer) vs.\ Lean lines of the rebuild, per theorem with its own rebuild (log
  scales), with marginal histograms.}
  \label{fig:asym}
\end{figure}

Over the theorems with their own rebuild (Fig.~\ref{fig:asym}): Own-layer paper words at the 10th / 50th / 90th percentile are 1,743 / 2,991 / 4,588 (ratio 2.6, CV 0.34);
rebuilt Lean lines 240 / 528 / 870 (3.6, CV 0.60); prover calls 10 / 20 / 69 (6.9, CV 0.86). Log--log Pearson
$r$ between words and Lean lines is 0.61; Spearman between words and calls 0.35, between Lean lines and calls
0.69.

\section{The inputs of the Lean prover}
\label{app:hint}
The 113 reported rebuilds were run with the paper, all direct dependencies of the original (cited by our
text or not), and the list of declarations that the hidden original proof cites (names and signatures, with
the prose statement for library entries; no proofs), mostly Mathlib names (median about 300 per unit).
Neither extra is needed; the method now gives only the paper and the results it cites. Rerunning the rebuild on 32 units (depths 1--10; 14 key,
15 technical, 3 routine) without the list, other inputs verbatim, 31 main proofs were completed; the one
failure is the largest unit, whose original run also needed escalation. Statement checks failed on 3 units,
each of which failed the same way on the original's first pass (the replay uses the statements before
correction). Against 6 controls with the list, cost changed by a median of about $1.2\times$ in tokens
($0.40$--$2.76\times$). Without the list the prover finds the Mathlib names itself, by name search and its own
knowledge: of the listed names absent from every other input, it used about two thirds as many as the
original did. Project-library names on the list almost all appear in the other inputs already (the
dependencies' statements and the definitions); the few that do not (0--4 per unit) are mostly notation. Giving only the paper and the results it cites (child units, definitions, and the library results the paper refers to by name, label or statement; no Mathlib entries, no uncited bookkeeping lemmas, no list), all 10 of 10 units (depths 1--9) were rebuilt by the same proof route and passed the statement check (one after escalation), at a median $1.17\times$ the original's input tokens; every library result the original uses turned out to be cited by our text. The prover found the withheld Mathlib and bookkeeping lemmas itself about as often as the original runs used them.

\section{Summary sufficiency for propositions and lemmas}
\label{app:lemma}
The receiver test of \S\ref{sec:suff} was applied to 886 appendix results of the Detailed Proof (174
propositions, 712 lemmas). For each, a compressor (gpt-6.2-sol, high effort) writes a short summary citing the
results it relies on (median 46 words, at most 82); the reader (medium effort) sees the result's statement,
the summary and the statements of the cited results, and sketches a proof; the judge (high effort) compares
the sketch with the written proof and the Lean source. Where the judge finds a gap, the summary is revised and
retested, at most twice. Final verdicts: 866 of 886 sufficient (propositions 159 of 174, lemmas 707 of 712);
the other 20 are partial and none insufficient.

\section{Definition check}
\label{app:def}
The statement cone of the 113 theorems contains 1,821 definitions (after removing instances, projections and
auxiliary declarations); the Detailed Proof names 1,320, and the other 501 are internal helpers described
inside the entries that use them. The definitions appendix grew from 287 entries to cover all 1,320. Each
was back-translated blindly by a translator that cannot see the Lean definition, and the translation was
shown in Lean to be the original definition (1,177), to correspond to it by a canonical isomorphism checked
by an independent auditor (34), or, after the prose was fixed, one of these (109). Objects the paper defines
by a choice are checked by showing that the Lean object satisfies the published specification. All proofs
compile with standard axioms only.
Among the 237 entries published before this check, 39 were wrong, each with a counterexample (e.g.\ a DVR
written for a commutative local ring, $r!$ for $n!$); all are now rewritten and pass. The check started
from one case: \emph{hermitian space} had been rendered without the adelic frame the Lean structure carries;
a standing convention in the front matter now states it.

\section{The hand-written reading, in detail}
\label{app:holtz}
\citet{holtz2026} (6 pages, dated 30 November 2026) derives RH from the same Lean proof by hand, guided by
Sernau's formalisation and Rubinstein's outline. Her parameters match ours (her $Q=18480$, the weights $2\log p$,
$\log d$ and $0$, and her $F=faB^4$, which is our $\log b\cdot\mathcal{B}$). Drawn as a roadmap, her note has the
same top-level plan as our root roadmap: an upper and a lower bound on the same quantity are compared, the result
is taken back to the prime count at $x$, and a one-sided criterion turns that bound into RH. Every step she states
has the role and direction of dependency of a box of ours, and none conflicts (Table~\ref{tab:holtz}). Where
the two differ, the difference is of one of four kinds; none is a disagreement about what the proof does.

\textbf{Same step.} Her upper bound (10), $c(Y)+2\delta_0\le n(h-mr_x)+o(nF)$, obtained from short columns and
their denominators, is the job of Theorem~2 (short forms). Her lower bound (11), $c(Y)+2\delta_0\ge nh-R_n-o(nF)$,
is the job of Theorem~4 (integral forms are long). Subtracting (11) from (10) gives
$mr_x\le R_n/n+o(F)$, the comparison of our root; her comparison of volumes by the product formula
(Proposition~5.1 and (9)) does the work of Theorem~4's own layer.

\textbf{Same role, her own route.} Three steps reach the same point by a route the Lean proof does not take.
(i)~\emph{The criterion.} Her Theorem~1.1 assumes a one-sided bound averaged over fourth powers $j^4$, and half of
her note (Sections~2--3) proves it: the sampling preserves the poles of a Mellin transform (her Lemma~2.1), Heath-Brown's
quadratic large sieve chooses the twist (Lemma~3.1), and Landau's theorem closes the argument. Our Theorem~1 is a
pointwise criterion, which implies hers but not conversely. (ii)~\emph{The cutoffs.} Her Lemma~4.1 removes the
auxiliary scale with the prime number theorem at a huge scale $X$; the Main Theorem's own layer obtains the same
identity and removes the auxiliary term with a one-sided window lemma. (iii)~\emph{The rank.} She works on a
selected subspace of any rank $n$ (``the comparison is valid at every positive rank''); the Lean proof works at
full rank. This is why her plan has no counterpart of Theorem~3 (enough forms), which our graph needs to fill the
space, nor of Theorem~4.4.

\textbf{Stated, not derived.} Some steps appear in her note as facts. The number of stages, $\sqrt{x}\le m<2\sqrt{x}$,
is stated at the start of her Section~5 and used in the size conversion (6), but not explained; our root box
\emph{Layers} gives the reason, a gain that grows like $1/m$ against a per-lift cost that grows like $m^2$. The
bounds (10) and (11) themselves, and the clearing cost $\delta_0$, are taken from her supplement, which is not
available, so the note asserts them without proof.

\textbf{Left open.} Her estimate (A), a bound on the signed finite-place contribution $R_n$, is ``outside the
scope of this note'', and her Corollary~5.2 is conditional on it. Theorem~4 bounds the
corresponding deficit pointwise by $3D_r\log b\cdot\mathcal{B}=3D_rF$, which is her sufficient condition $R_n\le CnF$
with $C\approx3$, uniformly, so (A) follows without cancellation across places or scales. This branch is the largest
of the Breakdown, 67 of 113 theorems; the effort is thus distributed in opposite ways, half of her note on the
criterion and most of our theorems on the estimate she leaves open.

\textbf{Caveats.} Her supplement, which contains (10), (11) and the definitions entering $R_n$, is
unavailable, so the match of $R_n$ is a match of roles, not of definitions; our bound is on the analogous
deficit of the Lean proof's construction, not literally on her $R_n$. Deeper than depth 2 we compared only
nodes where her note has content. All 12 matched explanation pairs are consistent; 11 differ in emphasis or
detail (she mostly says \emph{what} a step does; our cards also say \emph{how}).

\section{Scope of the check}
\label{app:scope}
We cite the original's background folder (about 48k of the 71k project code lines in the root closure; 20,110
of 29,836 declarations), neither translated nor re-proved. A preliminary triage of the 938 entries our papers
cite (three Codex judges, Fleiss $\kappa=0.83$; no sources checked) suggests that about half are the project's
own definitions and lemmas. These, and the 704 theorem-library entries our appendices prove, are not covered by
a Lean rebuild. The kernel recheck covers the original, not our papers.

\section{Process notes}
\label{app:process}
These notes record intermediate adjustments; the main text reports final results. The 113th theorem was split
off after the Lean round trip by the summary check and is re-proved inside its parent's verified rebuild. The
one-time patch after the Lean pass changed the precise statement in 109 units; equivalence was re-proved
automatically in 15 and by the prover in 89; in 5 it failed, and by rule the verified pre-patch paper stands.
Before the final summary check, two independent checkers compared every precise statement clause by clause
with Lean; the published text corrects 68 theorem statements, 47 proposition statements and 17 results proved
inside their parent's section. Each corrected statement was back-translated blind and proved equivalent again:
98 of 118 at once; of the other 20, 15 were reworded and re-verified, 1 passed on a second run, and 4 state a
special case of the Lean result that their proof covers (kept as written). Where the summary judge found a gap,
an editor (GPT-6.2 Sol) revised the summary under a 200-word cap, and routine lemmas a summary relied on were
promoted to named propositions (86 in all). Besides 11 escalations, 53 units resumed automatically after failed
calls or limits; 20 got a statement fix (27 fixes); 7 were reopened 8 times after three runner defects or to
continue a proof. Independence in detail: 106 of the 112 round-tripped rebuild files share no non-trivial line
with the original; the other 6 share 1--9 lines, almost all \lean{let}-abbreviations of objects named in the prose.

\section{Artifact audit of the original development}
\label{app:audit}
\textbf{Environment.} Lean toolchain \texttt{leanprover/lean4:v4.35.0}; Mathlib from the official
\texttt{leanprover-community/mathlib4} at commit \texttt{56a005855ea17e0b0958f73ec801ae140b0a1679}; the local
checkout used for the rechecks is at that commit with no local modifications. \lean{\#print axioms
riemannHypothesis} reports \lean{[propext, Classical.choice, Quot.sound]}.
\textbf{Source scan.} All 794 Lean files (573 in \lean{Lib}, 219 in \lean{New}, plus \lean{Statements} and
\lean{Main}), comments stripped, contain no \lean{native\_decide}, \lean{decide +native},
\lean{Lean.ofReduceBool}/\lean{reduceBool}, \lean{implemented\_by}, \lean{extern}, \lean{unsafe},
\lean{partial}, \lean{opaque}, \lean{axiom} declarations, \lean{sorry}, \lean{admit},
\lean{debug.skipKernelTC} or other \lean{debug.} options, \lean{maxRecDepth}, \lean{\#eval}/\lean{run\_cmd},
\lean{addDecl}, or user-defined \lean{elab}/\lean{macro}/\lean{syntax}. The 45 \lean{set\_option} lines are
elaboration settings (\lean{backward.isDefEq.respectTransparency false} 30, \lean{synthInstance.maxHeartbeats
200000} 9, \lean{synthInstance.maxSize 999} 5, \lean{warning.simp.varHead false} 1); the lakefile raises
\lean{maxHeartbeats} to 4,000,000 and the thread stack size. Three proofs use \lean{decide +kernel}, which adds
no axiom. A dependence on native evaluation would appear as \lean{Lean.ofReduceBool} in the axiom list.
\textbf{Independent rechecks.} We exported \lean{riemannHypothesis} with its closure (5.2\,GB) and checked it
with nanoda, an independently implemented Lean kernel, permitting only the three standard axioms: 209,630
declarations, no type-checker error (one pretty-printer error, in printing the axiom list; 4.5\,h).
\lean{leanchecker} replayed all 794 project modules with exit code 0 (3.1\,h). The development's README reports
that Comparator v4.35.0 also accepted the proofs; we did not rerun it.

\section{Detected issues in the original proof}
\label{app:issues}
The five kinds of Table~\ref{tab:problems}. Over all units the provers' reports yield 600 raw records, 532 after deduplication. Two blind judges (Opus,
Sonnet) assign each a side and decide whether it is load-bearing, with the original declaration attached; the
orchestrating model, not a human, settles disagreements (side: 88.0\%, $\kappa=0.65$; load-bearing: 80.6\%,
$\kappa=0.69$). A cross-family pair (Opus, gpt-6.2-sol) sorted the 32 into five kinds with 96.9\% agreement
($\kappa=0.96$). Examples (each checked against the source): (a)~\lean{StablyUnram} reads as unramifiedness
but states that the field contains a primitive 5040th root of unity; \lean{differentExp} is $v_p(e)+1$, not the
different exponent, and a later step needs it to be at most~1; \lean{firstMinimum} is $\min(1,\lambda_1)$ and
the cap is used. (b)~Lean makes every function total ($v_p(0)=0$, an infinite index is 0, $0^{-1}=0$), so a
statement that does not exclude these cases says less; once the proof relies on the default. (c)~The docstring
of \lean{isolation} omits an integrability premise the proof uses. (d)~Redundant hypotheses, and a local copy of
the Riemann Hypothesis definitionally equal to Mathlib's. (e)~A structure field that forces a dimension to be
positive.
Table~\ref{tab:issues-all} lists all 32, from the issues page of the project site, where each comes with its source location, the quoted declaration and a suggested fix.

{\small\begin{longtable}{@{}>{\raggedright\arraybackslash}p{0.045\linewidth}>{\raggedright\arraybackslash}p{0.19\linewidth}>{\raggedright\arraybackslash}p{0.28\linewidth}>{\raggedright\arraybackslash}p{0.28\linewidth}c c@{}}
\caption{\textbf{All 32 issues in the original proof, by kind; none is a logical error.} For each: the declaration, what its name or docstring suggests, what the Lean statement says, whether the proof depends on the difference (L.-b.), and the side (\emph{orig.}: the original only; \emph{both}: our text repeated or added to the misleading wording).}\label{tab:issues-all}\\
\toprule
\# & Declaration & Name or docstring suggests & What Lean says & L.-b. & Side \\
\midrule
\endfirsthead
\toprule
\# & Declaration & Name or docstring suggests & What Lean says & L.-b. & Side \\
\midrule
\endhead
\bottomrule
\endfoot
\multicolumn{6}{@{}l}{\emph{Name does not match content (6)}} \\
1.1 & \nolinkurl{Lift.KummerChart.differentExp} & The name reads as the exponent of the different of the Kummer extension (e $-$ 1 for a tame index e). & It is the proxy 0 if e = 1 and v\_p(e) + 1 otherwise; for tame e > 2 this is 1, not e $-$ 1. & yes & orig. \\
1.2 & \nolinkurl{Space.firstMinimum} & The name is the classical first successive minimum $\lambda{}_1$. & The definition is min(1, $\lambda{}_1$) (1 is inserted into the set); the docstring says "cut off at 1", the name does not. & yes & orig. \\
1.3 & \nolinkurl{StablyUnram} & The name reads as an unramifiedness condition on E/E$^{+}$ (and our prose paraphrased it that way). & The class asserts only that E contains a primitive 5040th root of unity. The docstring says so; the name does not. & yes & both \\
1.4 & \nolinkurl{Space.quotMeasure} & The name reads as a measure on the quotient $\Gamma$\textbackslash{}G. & It is a measure on G itself (Haar measure weighted by a cutoff) whose integrals of $\Gamma$-invariant functions equal quotient integrals; the docstring discloses this. & no & orig. \\
1.5 & \nolinkurl{StdTableau} & The name suggests the combinatorial standard tableaux (fillings with increasing rows and columns). & It is whatever finite set \nolinkurl{epsilon} picks among sets with a basis property and an alternant identity; no ordering condition appears. & no & orig. \\
1.6 & \nolinkurl{submoduleIndex} & "Index" reads as [M$'$ : M] for nested lattices M $\subseteq$ M$'$, finite. & Defined for any two submodules (via M $\cap$ M$'$) and 0 when infinite; both facts are in the docstring. & no & orig. \\
\multicolumn{6}{@{}l}{\emph{Boundary default values left unexcluded (10)}} \\
2.1 & \nolinkurl{Lift.KummerChart.cost} & A crossing cost built from the p-adic valuation of the crossed integer (v\_p(0) would be $\infty$). & \nolinkurl{padicValInt p 0 = 0}, so crossing 0 costs only d + 3a; the docstring states v\_p(0) = 0, the name and the formula v\_p(n) do not suggest it. & yes & orig. \\
2.2 & \nolinkurl{ArrowPair (field string_spec)} & The string loses one vector at each of the two transitions. & With $\mathbb{N}$ subtraction and s = 1 the pattern is 1, 0, 0 (the second step loses nothing); the docstring does not mention string\_spec. & no & orig. \\
2.3 & \nolinkurl{card_le_torsion_of_isotropic} & |W| $\le$ \ldots{} reads as a bound on the size of a (finite) family. & W is an arbitrary type and \nolinkurl{Nat.card W} is 0 if W is infinite, so the statement says nothing about infinite W. & no & orig. \\
2.4 & \nolinkurl{ClassMean.eq_top_of_eval_monomial} & A residue-field size bound counts elements available for interpolation. & \nolinkurl{Nat.card} is 0 for an infinite residue field, so the hypothesis then fails unless n + e = 0; the docstring does say "(0 if infinite)". & no & orig. \\
2.5 & \nolinkurl{Data.CostsSquares} & |c($\theta$\_$\iota$)/c(1)|$^{-}{}^2$ as an ordinary quotient, which needs c(1) $\neq$ 0. & Division and inverse are totalised and there is no \texttt{c 1 $\neq$ 0}; if c(1) = 0 the family is identically 0. & no & orig. \\
2.6 & \nolinkurl{exists_mFoldTwist_selmerLengthLe} & A finite valuation bound v($\iota{}\rho$\_p) $\le$ 9cr\_$\ell$, which (since \texttt{ellVal 0 = $\top$}) implies $\rho$\_p $\neq$ 0. & The type bounds $\|$($\iota{}\rho$\_p)$^{-}{}^1{}\|$, which holds trivially when the ratio is 0 because 0$^{-}{}^1$ = 0; so the type is weaker than the docstring. & no & orig. \\
2.7 & \nolinkurl{Filling.energy_le_of_level_pairs} & "linkEnergy $\le$ w$\nu{}^2$" reads as an ordinary real inequality, for any real w. & The bound is \texttt{ENNReal.ofReal (w $\nu{}^2$)}, which truncates negative values to 0, and the needed \texttt{0 $\le$ w} sits in a \nolinkurl{variable} line that the docstring never mentions. & no & both \\
2.8 & \nolinkurl{stepanov_count} & "q residue classes" reads as a finite residue field of size q. & No finiteness hypothesis: \nolinkurl{Nat.card} is 0 for an infinite residue field, where the statement becomes 0 $\le$ deg $\Phi$. & no & both \\
2.9 & \nolinkurl{TwistingData.finrank_excessCond_le_volume} & The docstring writes the genuine index [L : $\mathcal{I}$ $\cap$ L]. & \nolinkurl{Subgroup.relIndex} is 0 for an infinite index, which would make the bound read dim $\le$ 0; finiteness is not part of the statement. & no & orig. \\
2.10 & \nolinkurl{volume_inter_slab_eq_signed_sum} & An equality of Lebesgue volumes vol($\Omega$ $\cap$ $\Sigma$). & \nolinkurl{volume.real} is \nolinkurl{toReal} of the measure, which sends $\infty$ to 0; harmless here because the slab has finite volume, but not stated. & no & orig. \\
\multicolumn{6}{@{}l}{\emph{Docstring and statement do not match (7)}} \\
3.1 & \nolinkurl{CMLattice.exists_formal_parameter} & The opening "Let p $\ge$ 13 if (p/d) $\neq$ 1" reads as a hypothesis of the whole lemma. & p $\ge$ 13 appears only in the second (theta-series) clause; the first clause holds for every prime p. & yes & orig. \\
3.2 & \nolinkurl{isolation} & The hypothesis on each x reads as unconditional. & Hypothesis H is only required under the premise \nolinkurl{Integrable (holMinorsPi s w)}; the docstring omits this premise (the lemma establishes it and feeds it to H). & yes & orig. \\
3.3 & \nolinkurl{Data.IsMarked.sum_inducedPlace_sub_star_eq_zero} & A support hypothesis on G (vanishing outside $\Lambda$) and an identity between two plain sums. & No support hypothesis: G is arbitrary and every summand is masked by \texttt{ite ($\cdot$ $\in$ $\Lambda$)}; the statement is more general than the docstring. & no & both \\
3.4 & \nolinkurl{fittingIdeal.triangle} & The docstring names the specific module N + $\Sigma$\_\{j$\in$I\} Rv\_j (and its hypothesis is about that span). & The conclusion is existential (some K $\supseteq$ N containing the v\_j), and the hypothesis quantifies over all K $\supseteq$ N. & no & orig. \\
3.5 & \nolinkurl{formsMod} & Functions on G valued in O/p. & Values lie in \texttt{Unit $\to$ QuotSpan p}, a trivial wrapper that the docstring does not mention. & no & both \\
3.6 & \nolinkurl{IndexDvd (in Data.exists_indexDvd_Bmu_divisible)} & "S has index dividing p\textasciicircum{}l in the $\iota$-integral columns" reads as S $\subseteq$ integral columns with [integral : S] | p\textasciicircum{}l. & \nolinkurl{IndexDvd M N z} is a relative-index certificate with no containment N $\le$ M; S need not lie in the integral columns. & no & both \\
3.7 & \nolinkurl{IsFrobPacking} & For odd j $\le$ i\_$\sigma$, a collision $-$p\textasciicircum{}j t = $\sigma$* forces (t, j) = ($\sigma$, i\_$\sigma$). & The definition says: for odd j < i\_$\sigma$ there is no collision. Equivalent (the case j = i\_$\sigma$ forces t = $\sigma$ by cancellation), but stated differently. & no & orig. \\
\multicolumn{6}{@{}l}{\emph{Redundant or duplicate (5)}} \\
4.1 & \nolinkurl{card_le_torsion_of_isotropic (hypothesis _hc)} & c must be an involution for the bound (the docstring lists it first). & The involution hypothesis is named \nolinkurl{_hc} (Lean's marker for an unused binder) and the proof never uses it. & no & orig. \\
4.2 & \nolinkurl{Data.IsGoodDatum.exists_hecke_transfer (hypothesis hw)} & The splitness premise \nolinkurl{hw} (l differs from its conjugate) is presented as a separate hypothesis. & \nolinkurl{hw} follows from \texttt{h$\Lambda$.star\_notMem l hl}: if star l = l then l $\notin$ $\Lambda$, contradicting hl. & no & orig. \\
4.3 & \nolinkurl{exists_isPrimeTriangle} & The hypothesis on W is required separately at every level $\nu$, including $\nu$ = 0. & The $\nu$ = 0 instance follows from $\nu$ = 1 (take $\delta{}_0$ = $\delta$\textasciicircum{}$\ell$), and the conclusion only concerns $\nu$ > 0. & no & orig. \\
4.4 & \nolinkurl{Lift.KummerChart.PairingSide.exists_relLength_deepConstants_le (hypothesis hp)} & p $\ge$ 5 is an independent lower bound on the prime. & The separation and centre hypotheses already force p > 9 (if p $\le$ 9 then 6a $\le$ 6(a+$\eta$+W) < b\_i $\le$ (p$-$3)a $\le$ 6a). & no & orig. \\
4.5 & \nolinkurl{RiemannZetaZerosOnLine} & A second named proposition next to Mathlib's \nolinkurl{RiemannHypothesis}. & It is definitionally equal to Mathlib's \nolinkurl{RiemannHypothesis} (Statements.lean:3; Main.lean:6 proves it as \nolinkurl{riemannHypothesis}). A deliberate restatement in the statement file, not an error. & no & orig. \\
\multicolumn{6}{@{}l}{\emph{Conditions hidden in definitions (4)}} \\
5.1 & \nolinkurl{Filling.CharsAgree.exists_hasLevel} & The docstring promises a level j $\le$ $\varrho$. & The statement is just \texttt{$\exists$ j, S.HasLevel j $\gamma$}; the bound j $\le$ $\varrho$ follows only from the last clause of \nolinkurl{HasLevel} together with h : $\mathsf{g}$($\gamma$) = 0. & no & orig. \\
5.2 & \nolinkurl{IsPrimeTriangle (field detect)} & The docstring describes only the places, the separating element a and the cost bound c; the twists in play are 0 < e < t. & The \nolinkurl{detect} clause (a detecting set s whose size enters the cost) is not in the docstring and quantifies over every natural twist exponent e, not only e < t. & no & orig. \\
5.3 & \nolinkurl{Shape} & A shape allows any finite rank k = |$\kappa$| of X$_0$, including 0. & The field \texttt{k$_0$ : $\kappa$} makes $\kappa$ non-empty, so \texttt{Shape.k $\ge$ 1}; the docstring lists k$_0$ but not the consequence. & no & orig. \\
5.4 & \nolinkurl{SplitTameChar / StdExchange} & \nolinkurl{StdExchange} reads as a condition on every tame character of weight $\mu$, for any weight $\mu$. & The field \nolinkurl{weight_pos} makes \texttt{SplitTameChar E $\mu$} empty unless $\mu$ > 0 at every infinite place, so the character clause is vacuous for other $\mu$; StdExchange's docstring does not flag this. & no & both \\
\end{longtable}
}

\section{Deliverables and compression}
\label{app:compress}
\begin{table}[!htbp]
\centering\small
\caption{\textbf{The same proof at every size, from about 81k lines of Lean to a 650-word roadmap.} Size of each form of the proof, and its share of the main text of the Detailed Proof.}
\label{tab:compress}
\resizebox{\textwidth}{!}{\begin{tabular}{@{}lrr@{}}
\toprule
Form & Size & \% of Detailed Proof main text \\
\midrule
Lean, root closure & 29,836 declarations, 80.9k lines & \\
Detailed Proof in Human Language & 384,024 words main text; 835,625 in all & 100 \\
Full Proof (journal style) & 164 pages & \\
Proof Breakdown (text) & 55,107 words & 14.4 \\
Plain-words paragraphs (56 cards) & 7,266 words & 1.9 \\
Proof Roadmap root view (7 nodes) & 650 words & 0.17 \\
Proof Roadmap, root and four finer views (30 nodes) & 3,002 words & 0.78 \\
Plan views (113 cards) & 1,194 nodes & \\
\bottomrule
\end{tabular}}
\end{table}

\section{The root Proof Roadmap and the Background ablation}
\label{app:roadmapfig}
\begin{figure*}[!tp]
  \centering
  \includegraphics[width=\textwidth]{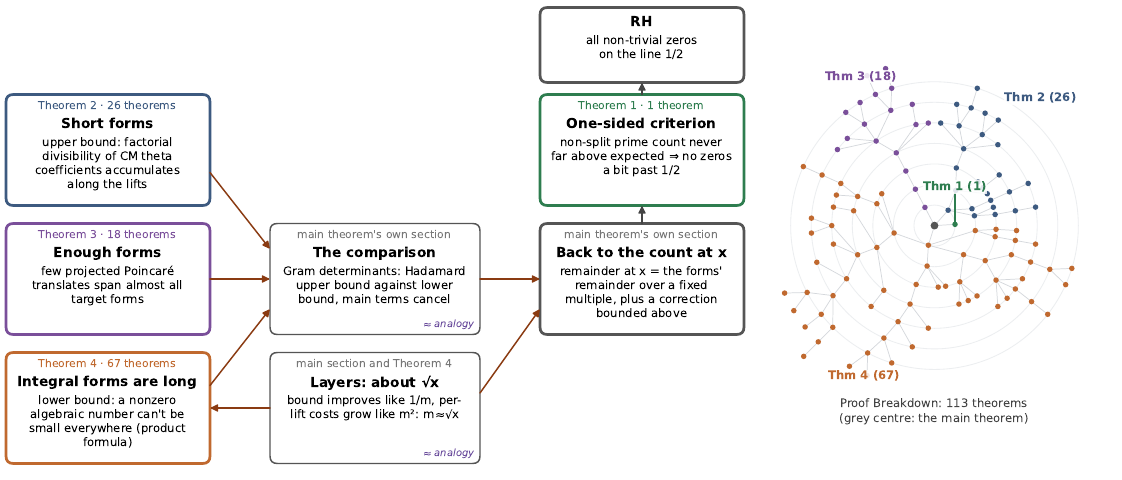}
  \caption{\textbf{Seven boxes give the plan of the whole proof; each theorem box sums up one branch of the Breakdown.} Left: the root Proof Roadmap. Right: the Proof Breakdown it summarises. Each box shows a name and a
  one-line summary in the reader's words; on the site a click opens the full text and links to the cards. The line above
  each name says which part of the Breakdown the box summarises: Theorems 1--4 with their subtrees (coloured; 1, 26, 18 and
  67 of the 113 theorems, colours as in Fig.~\ref{fig:concept}, panel~5) or the main theorem's own section (grey centre). ``$\approx$ analogy'': a comparison with Stepanov's
  method, set apart from the claim. Theorems 1--4 each open a finer view of 5--7 boxes.}
  \label{fig:roadmap}
\end{figure*}

Fig.~\ref{fig:roadmap} shows the root roadmap next to the Proof Breakdown it summarises; Table~\ref{tab:bg} lists the runs of the Background ablation (\S\ref{sec:exp-roadmap}).

\begin{table}[!htbp]
\centering\footnotesize
\caption{\textbf{The mechanism is found with or without the author's account; which known method frames the proof follows the background.} Background ablation. Each row is one blind run of the roadmap generator; the cards are the same.
Root: nodes / reader-visible words (rows 1--2 were run before the word limit).}
\label{tab:bg}
\setlength{\tabcolsep}{2.5pt}
\begin{tabular}{@{}>{\raggedright\arraybackslash}p{0.27\linewidth}cr >{\raggedright\arraybackslash}p{0.38\linewidth}@{}}
\toprule
Background $B'$ & Stepanov & Root & Known method framing the root \\
\midrule
No account (1) & yes & 7 / 821 & none \\
No account, no Stepanov & no & 9 / 846 & none (Liouville for the lower bound) \\
No account (2) & yes & 8 / 655 & local: multiplicity $\sqrt q$ vs.\ $m\approx\sqrt x$ \\
Survey, hinted & yes & 8 / 614 & Liouville, Stepanov--Bombieri \\
Survey, neutral & no & 8 / 639 & Chebyshev's $n!$ \\
Author's account & yes & 7 / 647 & Stepanov: small, divisible, non-zero \\
\bottomrule
\end{tabular}
\end{table}

\section{The site: the Proof Roadmap page and two Breakdown cards}
\label{app:shots}
\begin{figure*}[p]
  \centering
  \includegraphics[width=\textwidth,height=0.88\textheight,keepaspectratio]{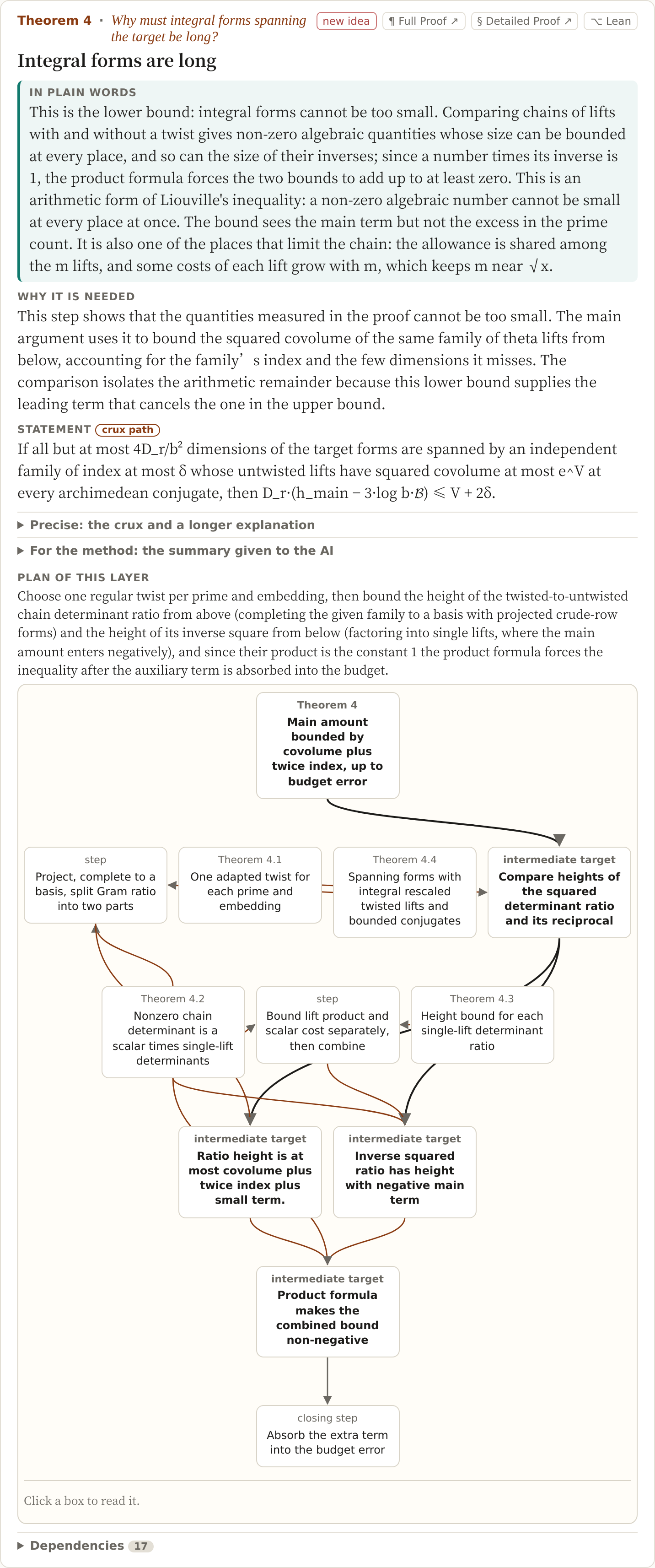}
  \caption{\textbf{A Breakdown card puts a theorem's idea in plain words, its role and its precise statement in one place.} Top level: Theorem~4 (``integral forms are long''). From the top: the
  question the theorem answers, its tier and links (Full Proof, Detailed Proof, Lean); a paragraph in plain words; why
  the parent needs it; the precise statement (on the crux path); folded, the crux, a longer explanation and the summary
  given to the reader model; the plan of the theorem's own layer as a diagram; and its dependencies.}
  \label{fig:shot-top}
\end{figure*}

\begin{figure*}[p]
  \centering
  \includegraphics[width=\textwidth,height=0.88\textheight,keepaspectratio]{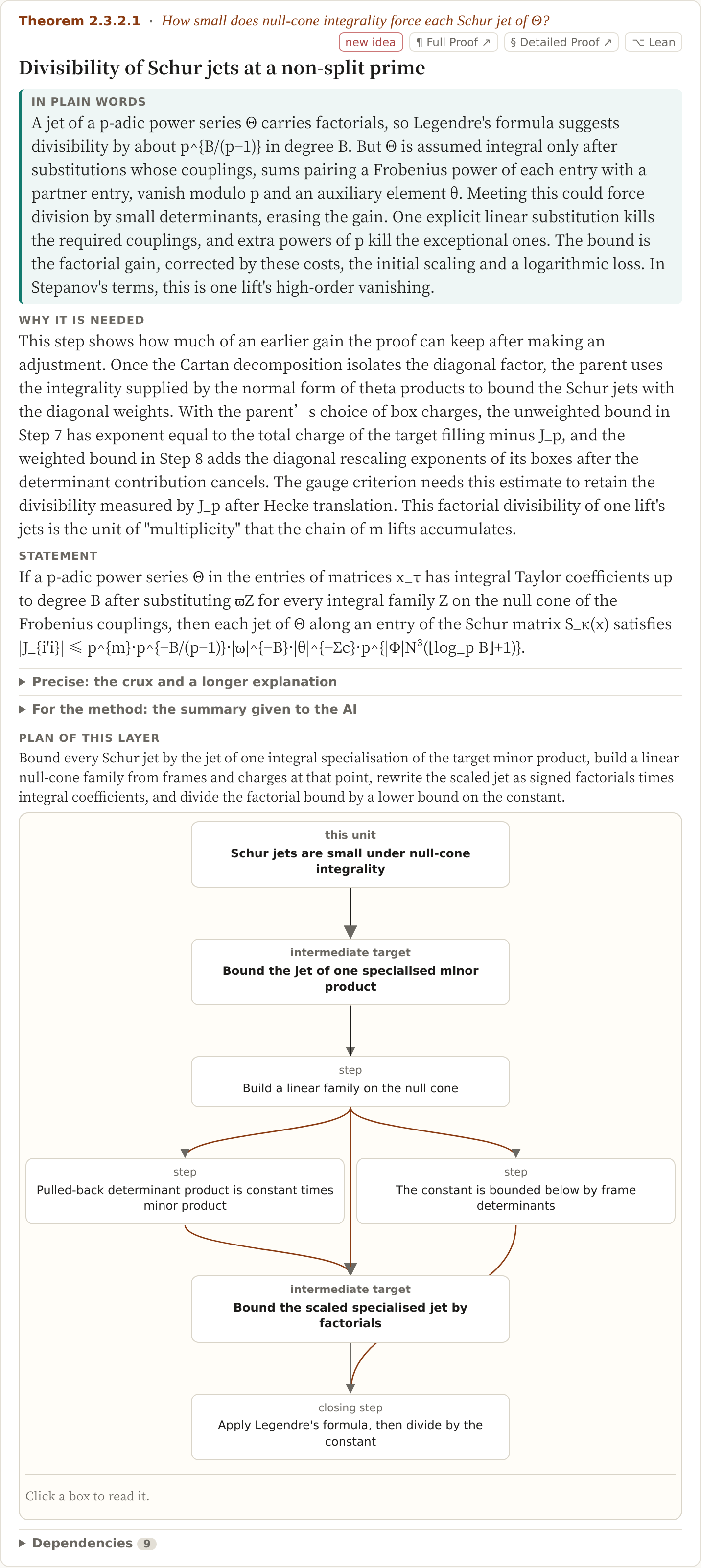}
  \caption{\textbf{Five levels down, a card has the same fields; here, the Stepanov-type core of the proof.} Theorem~2.3.2.1 (divisibility of Schur jets at a non-split prime). The same fields as Fig.~\ref{fig:shot-top}. This is the Stepanov-type core of the proof: the
  plain-words paragraph names the factorial gain predicted by Legendre's formula and the costs that correct it, and the
  plan view shows the steps of this theorem's own layer.}
  \label{fig:shot-deep}
\end{figure*}

The Proof Roadmap page of the project site (English),
\url{https://josephzz.github.io/Understanding-the-Riemann-Hypothesis-Proof/}, opens with the Background that fixes the
reader's codebook $B'$, then shows the roadmap (Fig.~\ref{fig:roadmap}), then one paragraph per step of the roadmap. Its
text is reproduced below as typeset, from the same source the site is built from. Two cards of the Proof Breakdown follow
as screenshots: a top-level theorem and a theorem five levels down (Figs.~\ref{fig:shot-top}, \ref{fig:shot-deep}).

\begin{framed}
\footnotesize\setlength{\parskip}{1.5pt}
\par\medskip\noindent{\large\textbf{Background}}\par\smallskip
\par\smallskip\noindent\textbf{\textit{What any reader of an RH proof brings}}\par
\par\noindent Dirichlet L-functions and GRH. For a Dirichlet character $\chi$ mod q, L(s, $\chi$) = $\Sigma$ $\chi$(n)n$^{-s}$ has an Euler product, continues to the whole plane (with a simple pole at s = 1 when $\chi$ is principal), satisfies a functional equation s $\leftrightarrow$ 1 $-$ s when $\chi$ is primitive, and has no zeros on Re s = 1. GRH says L($\rho$, $\chi$) $\neq$ 0 whenever Re $\rho$ $>$ 1/2 ($\rho$ $\neq$ 1 if $\chi$ is principal). RH is the case of the trivial character, where L(s, $\chi$) = $\zeta$(s); non-trivial zeros with Re s $<$ 1/2 are reflected to Re s $>$ 1/2 by $\xi$(s) = $\xi$(1 $-$ s), where $\xi$(s) = $\pi^{-s/2}\Gamma$(s/2)$\zeta$(s).\par
\par\noindent Zeros and primes: the explicit formula. The logarithmic derivative $-$L$'$/L(s, $\chi$) = $\Sigma$ $\Lambda$(n)$\chi$(n)n$^{-s}$ is a sum over prime powers weighted by the von Mangoldt function $\Lambda$. Transforming a smoothed sum of $\Lambda$(n)$\chi$(n) over n $\le$ x gives a function whose poles in the critical strip are at the zeros of L, with residues proportional to their multiplicities. So a zero with real part $\sigma$ shows up in prime counts as a fluctuation of size about x$^{\sigma}$, and ``no zeros to the right of 1/2'' is equivalent to ``prime counts have error O(x$^{1/2+\varepsilon}$) for every $\varepsilon$ $>$ 0''. For suitably smoothed counts, such as the one used here, the error is then of square-root size.\par
\par\noindent One-sided criteria (Landau). Landau's theorem says that if a function A(v) is eventually non-negative, its Laplace transform $\int$A(v)e$^{-sv}$dv has a singularity at the real point of its line of convergence. Consequence: a bound on a prime count from one side only can already exclude zeros, as long as the residues on the real axis to the right of the bound are non-negative. Controlling those signs is where zero-density theorems come in: they say that only few quadratic twists L(s, $\chi\cdot\chi_{d}$) have zeros in a given region to the right of 1/2.\par
\par\noindent Number fields. Splitting of primes in an imaginary quadratic field K = $\mathbb{Q}$($\surd-$d); cyclotomic fields and their places; and the product formula: for a non-zero algebraic number $\alpha$, the product of its suitably normalised absolute values over all places is 1.\par
\par\smallskip\noindent\textbf{\textit{The existing tools the proof rests on}}\par
\par\noindent Stepanov's method. For a curve C of genus g over $\mathbb{F}_{q}$, RH is equivalent to |\#C($\mathbb{F}_{q^n}$) $-$ q$^n$ $-$ 1| $\le$ 2g$\cdot$q$^{n/2}$ for all n. Stepanov's method (also in Bombieri's form) builds an auxiliary function that vanishes to high order M at every point to be counted, while its degree stays controlled. Counting zeros with multiplicity against the degree bounds the number of points; the best choice is M $\approx$ $\surd$q, which gives the $\surd$q error. The key resource is multiplicity, vanishing to high order: Stepanov obtained it with (Hasse) derivatives, Bombieri with p-th powers and the Frobenius.\par
\par\noindent Liouville's principle and heights. A non-zero algebraic number cannot be small at every place at once: by the product formula, its sizes over all places multiply to 1. This is Liouville's inequality in general form. Auxiliary-polynomial arguments in Diophantine approximation and transcendence (Thue--Siegel, Gelfond--Schneider, Baker) pair an upper bound (the auxiliary object is small because it vanishes a lot) with this lower bound.\par
\par\noindent [Interpretation] Stepanov's method has the same shape; there the lower bound is that a non-zero function has as many zeros as poles, the function-field product formula.\par
\par\noindent Theta lifts on unitary groups. For a pair of unitary groups (U(V), U(W)), the Weil representation gives a theta kernel, and integrating a form on one group against it gives a theta lift to the other (Weil, Howe, Kudla, Rallis). Seesaw identities (Kudla) say that for two dual pairs (G, G$'$) and (H, H$'$) with H $\subset$ G and G$'$ $\subset$ H$'$, lifting up one side and restricting gives the same pairing as lifting up the other: $\langle\theta$($\pi$)|$_{H}$, $\sigma\rangle$ = $\langle\pi$, $\theta$($\sigma$)|$_{G'}\rangle$. On a definite space a lift is a finite weighted sum over classes, so with algebraic input it stays algebraic, with controlled denominators.\par
\par\noindent Algebraic modular forms on definite unitary groups (Gross). When the group is compact at infinity, automorphic forms are functions on a finite set of classes: the space is finite-dimensional and has an integral structure, and its dimension is at most the number of classes times the dimension of the weight, the classes being counted by a mass formula.\par
\par\noindent Factorials are divisible by primes (Legendre): v$_{p}$(n!) $\approx$ n/(p $-$ 1). Theta functions of a CM elliptic curve (complex multiplication by K) have algebraic Taylor coefficients after scaling by a CM period (Shimura; Chowla--Selberg). At primes p that do not split in K, the coefficients are p-integral in a suitable normalisation, so the high derivatives, which are Taylor coefficients times factorials, are divisible by about p$^{n/(p-1)}$. Only these non-split primes take part.\par
\par\noindent Poincaré series (Godement): averaging a function over a group produces automorphic forms whose inner products can be computed by unfolding.\par
\par\noindent Technical inputs. The proof as written also needs Hecke operators; Galois representations attached to forms on definite unitary groups with local--global compatibility; Ribet's method, which bounds congruences between forms by Bloch--Kato Selmer groups, with Taylor--Wiles auxiliary primes and Katz's p-adic L-functions for CM fields; Labesse's base change for unitary groups; and Siegel's lemma, Behrend's construction, Hadamard's inequality and Siegel--Walfisz. In our judgement these are essential to the proof as written but not to its idea.\par
\par\smallskip\noindent\textbf{\textit{The author's account}}\par
\par\noindent Alpöge's note describes the argument as ``a descendant of Stepanov's''. Multiplicity, he writes, is hard to find over the integers, ``corresponding to something like differentiating whole numbers''. The ``simple, new, Fourier-analytic ideas'' of a toy setting led them to examine chaining theta lifts, so that the same tricks would recur ``in a natively automorphic manner'', each lift mimicking multiplicity. His one showcase line: for a von Mangoldt sum of length X, the length of the chain that Claude suggested was $\surd$X (``And yet, what else could it be?'').\par
\par\noindent The note's timeline, which Claude compiled and which the author says he may revise, names several things that do not appear in the Detailed Proof: a toy quadric with Gauss sums and iterated Parseval, covers of GL$_2$ and GL$_5$, and multiplicity 2 on O(2, n). The version explained here is the compact edition of his Lean proof (grh-compact): a shorter rewriting that follows the same method, with many steps proved by other arguments. Our documents cannot tell whether those items were in the longer edition or only on the route to the proof. On our reading, other ideas survive in changed form: the sign he found in the Guinand--Weil explicit formula becomes Landau's one-sided criterion (Theorem 1 (\S{}1)), and his determinant positivity becomes the product-formula comparison of chain determinants (Theorem 4 (\S{}4)).\par
\par\medskip\noindent{\large\textbf{The route, step by step}}\par\smallskip
\par\noindent With this background the proof can be said in four steps. First, zeros to primes: a zero of a Dirichlet L-function to the right of the critical line would make a smoothed count of certain prime powers exceed its expected value by more than square-root size, for arbitrarily large x (Theorem 1 (\S{}1)). Second, primes to forms: that excess is measured by automorphic forms with algebraic-integer values on unitary groups, built from Poincaré series and theta lifts. Third, in the author's terms Stepanov over the integers: these forms are divisible by high powers of the relevant primes, so after dividing that out they are small (Theorem 2 (\S{}2)); being non-zero and algebraic, they cannot be too small (Theorem 4 (\S{}4)); the excess appears only in the upper bound, so comparing the two controls it. Fourth, multiplicity: a chain of m theta lifts multiplies the divisibility by m, so the error falls like 1/m, and m $\approx$ $\surd$x gives square-root cancellation up to a factor x$^{\varepsilon}$, the strength RH needs.\par
\par\noindent \textbf{1. Short forms.} One rational rescaling sends integral forms to target forms whose lift chains have log-size at most the input size plus the main amount minus m times the remainder, up to a small allowance, with small index. Theta coefficients times factorials gain, once per lift, factorial-sized divisibility at each non-split prime below a cutoff; dividing it out keeps integrality on a controlled-index submodule and shrinks size. A level prime absorbs the expected net cost, leaving the remainder once per lift. Why: Upper bound; brings the remainder in.\par
\par\noindent \textbf{2. Enough forms.} Few translates of Poincaré series images span all but a tiny fraction of the target forms, within the index allowance. Why: Theorem 4 needs it.\par
\par\noindent \textbf{3. Integral forms are long.} For a nearly spanning family of small index, any common upper bound for its log Gram determinants over all conjugates, plus twice its index, is at least the dimension times the main amount, up to small error. Per prime, an adapted twist makes each lift cost its share (some theta coefficient is no more divisible than its factorial predicts); integrality bounds the other way; the product formula reconciles them. Why: Lower bound with the same main amount.\par
\par\noindent \textbf{4. The comparison.} Theorems 2 and 3 give a nearly spanning family of target forms. By Hadamard, the log Gram determinant of their lift chains is at most, per form, the main amount minus m times the forms' remainder, plus a small error, at every conjugate; Theorem 4 shows that such a common upper bound, plus twice the index, is at least about the main amount per dimension. So m times the remainder, divided by the normalising factor, is at most a tiny power of x. The new idea: the forms are small because highly divisible, yet not too small, being non-zero and algebraic. Why: Here the remainder is bounded. (Analogy: Shaped like Stepanov's method)\par
\par\noindent \textbf{5. Number of layers: about $\surd$x.} The remainder enters once per lift but the allowance, after normalisation, does not grow with m, so the bound improves like 1/m; m about $\surd$x gives square-root size up to a tiny power. Per-lift costs in Theorem 4 grow like m$^2$, so m is kept at most about 2$\surd$x. Why: Sets the exponent 1/2. (Analogy: As Stepanov's multiplicity about $\surd$q gives the $\surd$q error)\par
\par\noindent \textbf{6. Back to the count at x.} For each large x there are data (the number m of lifts, two scales, places of a cyclotomic field) for which the remainder at x equals the forms' remainder over a fixed multiple, plus a correction that a well-chosen second scale makes negligible from above. Why: Gives the bound Theorem 1 needs.\par
\par\noindent \textbf{7. One-sided criterion.} If, for every prime d in a suitable class, the remainder at x is below 1/$\surd$x times a tiny power of x, no Dirichlet L-function of that modulus vanishes right of 1/2 plus a small margin. A zero-density estimate picks d whose twists vanish nowhere near the putative zero; the transform's real residues then have one sign, and Landau's theorem rules the zero out. Why: The arithmetic gives only an upper bound.\par
\par\medskip\noindent{\large\textbf{What is new}}\par\smallskip
\par\noindent The Detailed Proof cites no earlier source for the following, and we know of none; we list them as new to this proof, with the basis for each. The documents themselves make no claims about the literature.\par
\par\noindent 1. The route: GRH reduced to a one-sided bound on non-split prime remainders, uniformly over a residue class of auxiliary primes, and that bound proved by an upper-versus-lower comparison of the same integral automorphic forms (our judgement; no source is cited for it).\par
\par\noindent 2. The sign device: the quadratic twist enters the explicit formula with the opposite sign, and choosing d by a zero-density theorem removes its zeros, so a one-sided bound suffices. The Detailed Proof calls this ``the new point'' of Theorem 1 (\S{}1), relative to its inputs; whether the combination appears earlier, the sources do not settle.\par
\par\noindent 3. Chains of about $\surd$x theta lifts as a substitute for multiplicity (the author's description): the factorial divisibility adds along the chain, so the prime excess appears m times in the upper bound and not in the lower one.\par
\par\noindent 4. Divisibility of composite lifts at non-split primes (Theorem 2.3 (\S{}2.3)), and the rescaling that turns it into smallness (Theorem 2 (\S{}2)); built from known inputs, no prior source cited.\par
\par\noindent 5. The iterated seesaw identity along a chain, with one constant for all twists (Theorem 2.1 (\S{}2.1)), adapted from Kudla's seesaw and B. Wang's unfolding; towers of theta lifts are classical, and the new part is the uniform constant.\par
\par\noindent 6. Spreadness and the greedy logarithmic-potential argument (Theorem 3 (\S{}3)); the notion is defined in the proof, the techniques behind it are standard.\par
\par\noindent 7. The height comparison of twisted and untwisted chain determinants, with one adapted twist per prime and identification (Theorem 4 (\S{}4)); the tools are known, the comparison family is the proof's own.\par
\par\noindent 8. The two-scale identity and the window lemma; whether the window lemma itself is known is not settled by the sources.\par
\par\noindent Known tools used as is or adapted, which belong to the background rather than here: prime remainders of this kind (smoothed, twisted Chebyshev sums), Landau's one-sided criterion, Kudla's seesaw, and Ribet's method with Bloch--Kato Selmer groups.\par
\par\medskip\noindent{\large\textbf{Position and limits}}\par\smallskip
\par\noindent [Interpretation] Relation to the Langlands program and to Deligne. The tools come from the arithmetic side of the Langlands program, but the conclusion is not a consequence of functoriality, which concerns continuation and transfer of L-functions, not the location of their zeros. Unlike Deligne's proof of the Weil conjectures, there is no cohomological interpretation of the zeros and no Frobenius whose eigenvalues they are. Positivity comes from the product formula, and the zeros are reached only indirectly, through prime counts and the one-sided criterion of Theorem 1 (\S{}1).\par
\par\noindent [Interpretation] Why Dirichlet L-functions. The bridge between primes and forms is abelian: the infinite places of E = $\mathbb{Q}$($\surd-$d, $\zeta_{N_1}$) form a torsor under ($\mathbb{Z}$/N$_1$)$^{\times}$, so they sort primes by residue class, and Theorem 1 (\S{}1) reaches every L(s, $\chi$) by orthogonality of characters. RH for $\zeta$ is not proved by a separate, simpler route; it is the case q = 1 of the full argument. An L-function of a non-abelian automorphic representation would need prime sums weighted by Hecke eigenvalues; the sources do not discuss whether the method extends.\par
\par\noindent [Interpretation] Where the Euler product is used. The Davenport--Heilbronn function has a functional equation like a Dirichlet L-function but zeros off the line, and no Euler product. Here the Euler product enters at the start: the prime remainder is defined through the von Mangoldt function, and its residues are the zeros through L$'$/L. From then on the argument concerns primes only, and a function without an Euler product has no prime remainder to work with.\par
\par\medskip\noindent{\large\textbf{How to read the rest of the site}}\par\smallskip
\par\noindent The site presents the proof in six parts that share one numbering: every theorem has a section number in the Detailed Proof. On this page a theorem name opens that theorem in the Proof Breakdown, and a \S{} number or a proposition or lemma name opens it in the Detailed Proof.\par
\par\noindent Proof Roadmap (this page): the roadmap of the proof, with a small roadmap for each main theorem, the background, one paragraph per step, and what is new. Paragraphs marked Interpretation are readings of the proof, not proved statements.\par
\par\noindent Navigable Proof Breakdown: start at the Main Theorem and follow the ``why'' links down to any theorem. The left pane shows the tree of theorems in radial, outline or tree view. The right pane shows a card for the selected theorem with its statement, the key idea and why it is needed, followed by folds for its sub-theorems, propositions and lemmas, a longer explanation, and the summary used by the AI method. Icon links on the card open the theorem's section in the Detailed Proof and its Lean declaration.\par
\par\noindent Full Proof (journal style): the whole proof as one paper of about 160 pages, written the way a journal prints it: new ideas proved in full, routine steps condensed. At the end of each section the corresponding part of the Detailed Proof can be expanded in place.\par
\par\noindent Detailed Proof in Human Language: the precise mathematical translation of the Lean proof, with 113 theorems, one per section, and their propositions; the lemmas are in the appendices. The front matter, Statement of results and plan of the proof, states the Main Theorem and the theorems at depth 1 and 2; the list of theorems and propositions is at the end.\par
\par\noindent AI Explanation Method: how the explanations and the Detailed Proof were made, in three tabs: Overview, Method details and Results, the results of the checks on the explanations and the Detailed Proof.\par
\par\noindent Detected Issues in the Original Proof: places where a name or docstring of the original Lean code reads differently from what the code states; none of them affects correctness.\par
\par\medskip\noindent{\large\textbf{The finer views}}\par\smallskip\scriptsize
\par\noindent On the site each theorem box of the root opens its own roadmap in place. Every box of the four finer views is listed below with its headline and what it gives; how and why are on the site.\par
\par\smallskip\noindent\textbf{\textit{One-sided criterion: Theorem 1 (one-sided criterion). Fix a modulus and a residue class of primes d, all $\equiv$ 7 mod 8 and prime to the modulus. Suppose that for every such d the remainder at x is eventually at most x raised to the power $\beta$ minus 1, for some $\beta$ above 1/2. Then no Dirichlet L-function of that modulus vanishes to the right of $\beta$.}}\par
\par\noindent \textbf{Pick a good d.} \emph{zero-density estimate: some d in the class has twists zero-free there.} For any height and any $\beta$ above 1/2, some prime d in the class makes every twist of an L-function of the modulus by the quadratic character of $\mathbb{Q}$($\surd-$d) zero-free right of $\beta$ up to that height.\par
\par\noindent \textbf{Explicit formula.} \emph{explicit formula: untwisted zeros count plus, quadratic-twist zeros minus.} In the logarithmic variable the remainder has a meromorphic Laplace transform. Its residue at a point counts zeros of the untwisted L-functions positively and zeros of their quadratic twists negatively, divided by a factor positive on the real segment between 0 and 1.\par
\par\noindent \textbf{Signs on the real axis.} \emph{with that d, residues on the real segment are nonnegative.} With that d, only untwisted zeros contribute on the real segment right of $\beta$, so the residues there are real and non-negative; from 1 onward there are none, since L-functions do not vanish on the line of real part 1.\par
\par\noindent \textbf{Landau's lemma.} \emph{Landau: upper bound plus nonnegative real-axis residues $\Rightarrow$ all residues vanish right of $\beta$.} The eventual upper bound on the remainder, together with non-negative real residues right of $\beta$, forces every residue right of $\beta$ to vanish.\par
\par\noindent \textbf{Reading off the zero.} \emph{orders of the L-functions sum to zero: no zero at that point.} At the putative zero the residue vanishes and no twist vanishes there, so the orders of the untwisted L-functions, all non-negative, sum to zero; the given L-function does not vanish there.\par
\par\smallskip\noindent\textbf{\textit{Short forms: Theorem 2 (short forms). One positive rational multiple of the projected Poincaré maps (average a source form into a Poincaré series, translate by a finite group, project to target forms) sends a spanning set of integral ramified source forms to target forms whose untwisted lift chains have log-size, at every conjugate, at most the main amount minus m times the remainder, plus a small error; and any finite family of images of integral ramified source forms has index at most the number of translates times the dimension times a small allowance.}}\par
\par\noindent \textbf{Seesaw identity.} \emph{iterated Kudla seesaw: m theta lifts form one composite lift, up to a constant.} For every twist, the chain of m theta lifts of a Poincaré series equals, up to one fixed constant, a composite lift through definite unitary spaces.\par
\par\noindent \textbf{How big the combined lift is.} \emph{archimedean bound: net factorial cost plus divisibility to repay.} For the trivial twist, its squared values at every conjugate are at most the input bound times the exponential of the sum of the factorial cost net of the level prime (a divisibility-reduced cost plus twice the log of the guaranteed divisibility) and a small error.\par
\par\noindent \textbf{Divisibility at one prime.} \emph{Legendre's count: below a cutoff, non-split divisibility grows one copy per lift, less losses.} For each non-split prime below a fixed cutoff, on a submodule of small index, the composite lift is divisible by the guaranteed power of that prime minus an allowed loss, for every twist of modulus prime to it; at the level prime denominators stay controlled, and at other primes there is no loss. (Analogy: Like vanishing to high order in Stepanov's method, multiplicity grows with each lift)\par
\par\noindent \textbf{A large prime chosen in advance.} \emph{the large prime absorbs the expected net cost, leaving the deviation once per lift.} The factorial cost net of the level prime and of the guaranteed divisibility is at most the main amount minus m times the remainder, up to a small error. (Analogy: This resembles subtracting the main term from a prime count)\par
\par\noindent \textbf{Dividing out.} \emph{divide out the guaranteed prime powers: still integral, now small.} Start from a spanning set of short integral forms. Divide out the guaranteed prime powers, net of the allowed losses (and clear denominators with a power of the level prime): integrality survives at each prime on the small-index submodule, and the rescaling's archimedean cost cancels the size bound's divisibility term. The losses summed over primes and translates, and the projection to target forms, fit in the allowance. (Analogy: As Liouville-type arguments trade known divisibility for smallness)\par
\par\smallskip\noindent\textbf{\textit{Enough forms: Theorem 3 (enough forms). The source and target spaces are non-zero, and a few translates of the projected Poincaré maps, applied to ramified source forms, span all but a tiny share of the target forms; the number of translates times the source dimension is at most a logarithmic multiple of the target dimension (Theorem 2 turns this count into the index bound used at the root).}}\par
\par\noindent \textbf{Free starting values.} \emph{trivial stabilisers: source forms are free values at class representatives.} Source forms are arbitrary values at finitely many class representatives, in a weight space, because the stabilisers are trivial; so the source space is non-zero.\par
\par\noindent \textbf{Unfolding.} \emph{Godement unfolding: correlations of Poincaré translates become amplitude sums.} Correlations between translates of Poincaré series equal a positive volume times explicit amplitude sums.\par
\par\noindent \textbf{Second moment.} \emph{second moment: translates are nearly orthogonal on average.} The total correlation energy of the translates is at most a (1 + tiny) multiple of the main energy: on average they are nearly orthogonal. (Analogy: This plays the role near-orthogonality plays in large-sieve inequalities)\par
\par\noindent \textbf{The target is not too big.} \emph{Gross's dimension bound and the mass formula: the target is not too big.} The good projection discards only a tiny share of the identity, by character degrees of general linear groups over finite fields; the target dimension is at most the group order times weight dimension times mass.\par
\par\noindent \textbf{Still spread out after projecting.} \emph{Cauchy--Schwarz and pigeonhole: the projected translates are nearly spread.} The projected translates are spread, with a tiny error.\par
\par\noindent \textbf{Ramification is cheap.} \emph{using only ramified source forms loses little; the target is non-zero.} Restricting to ramified source forms costs a share at most the number of places over the level prime divided by the level prime minus one, which is tiny, so spreadness survives; that the target is non-zero is shown separately.\par
\par\noindent \textbf{Greedy selection.} \emph{greedy choice of translates until the uncovered part is tiny.} Choose translates one at a time, each adding the most dimension. A logarithmic potential in the uncovered share drops by at least the cost of one translate per step until the uncovered share is tiny. (Analogy: As in greedy set cover, the logarithm comes from the shrinking uncovered share)\par
\par\smallskip\noindent\textbf{\textit{Integral forms are long: Theorem 4 (integral forms are long). Suppose an independent family of target forms spans all but a tiny fraction of the target space, has small index, and the Gram determinants of its untwisted lift chains have logarithm at most some bound at every conjugate. Then that bound plus twice the index is at least the dimension times the main amount, up to a small error.}}\par
\par\noindent \textbf{A good twist for each prime.} \emph{Ribet's method: per prime and embedding, a twist with few congruences.} For each prime $\ell$ and embedding, one twist of modulus prime to $\ell$ such that, at all its powers used along the chain, the lifts have few congruences modulo $\ell$ and the inverse L-value ratios have controlled height; the total over all $\ell$ fits the allowance.\par
\par\noindent \textbf{Splitting the chain by layer.} \emph{chain determinant = scalar $\times$ product of single-lift determinants.} The chain determinant is non-zero for every twist and equals a scalar to the power of the dimension times the product of the m single-lift determinants; for the chosen twists, the ratio of the twisted to the untwisted scalar, inverted and squared, has controlled height.\par
\par\noindent \textbf{What one layer costs.} \emph{via twisted Hecke L-values, sharp theta divisibility bounds each lift's cost.} For each lift, the ratio of untwisted to twisted single-lift determinants has height at most minus the dimension times that lift's share of the main amount, plus a small error.\par
\par\noindent \textbf{Extra rows to complete a basis.} \emph{auxiliary forms complete a basis at small cost.} Auxiliary forms complete the family to a basis; their twisted chains become integral after one cheap rescaling and their untwisted chains have controlled size, so the few missing directions cost little.\par
\par\noindent \textbf{Bound from integrality.} \emph{integrality and Hadamard--Fischer bound the height of the determinant ratio.} The ratio of twisted to untwisted chain determinants has height at most the given bound plus twice the index, up to a small error.\par
\par\noindent \textbf{Product formula.} \emph{product formula: a nonzero algebraic number can't be small everywhere.} The square of that ratio times the inverse squared ratio is the constant 1, whose height is non-negative by the product formula; adding the two height bounds gives the statement. (Analogy: As in Stepanov's method, where a function has as many zeros as poles)\par

\end{framed}

\section{Earlier tests on the superseded roadmap}
\label{app:sel}
All tests in this appendix used the earlier, tree-wired roadmap (12 root nodes and 29 more in four expansions,
selected across depths, with contracted ``via'' edges), not the roadmap of \S\ref{sec:roadmap}. Readers and
judges are models; identical runs differ by up to 4 of 28 T2 answers.
\textbf{Abstraction tests.} Two readers (GPT-6.2 Sol, Claude Opus 5.5) read one kind of material and nothing else;
one judge grades. T1: write the top-level proof with the named results as black boxes (8-step rubric); T2: 14 why
and what-if questions; T3: name the top-level part and the role of 30 deeper units shown without numbers
(Table~\ref{tab:abstr}). At equal length the root roadmap did not beat a prose route; it led only with its
expansions, at several times the length.

\begin{table}[!htbp]
\centering\footnotesize
\caption{\textbf{On the superseded roadmap, model readers did no better than from prose of the same length.} Abstraction tests on the superseded roadmap (sums over two readers). T1: rubric steps fully present
(of 16); T2: correct answers (of 28) and correct what-if answers (of 10); T3: correct node and role (of 60).}
\label{tab:abstr}
\setlength{\tabcolsep}{3pt}
\begin{tabular}{@{}lrrrrrr@{}}
\toprule
Material & Words & T1 & T2 & what-if & T3 node & T3 role \\
\midrule
Root statement only & 55 & 2 & 4 & 3 & 38 & 44 \\
Breakdown top (cards) & 779 & 12 & 14 & 7 & 39 & 41 \\
Prose route & 534 & 9 & 17 & 8 & 46 & 52 \\
Root roadmap only (labels) & 553 & 2 & 16 & 6 & 51 & 48 \\
Roadmap with expansions (labels) & 3,109 & 4 & 22 & 10 & 56 & 49 \\
Roadmap + node text & 4,557 & 15 & 20 & 9 & 57 & 45 \\
\bottomrule
\end{tabular}
\end{table}

\textbf{Surprise.} For each of the 112 non-root units, two readers (GPT-6.2 Sol, Claude Opus 5.5) saw the main
statement (or the root roadmap), the parent's statement, the parent's plan view with the unit removed, and the
siblings' statements, and predicted the unit's statement and role; a judge scored each prediction 0--3. The 21
units that are themselves roadmap nodes average 1.52 against 1.71 for the other 91 (AUC 0.39); with the root
roadmap in context, 1.38 against 1.69 (AUC 0.33), because the roadmap names the top-level theorems. 48 contracted
units score at least 2; 7 kept units score at most 1, among them Theorems 1 and 2.
\textbf{Completion and ablation.} The gaps are the 14 units on contracted ``via'' levels and 20 omitted units
(stratified by depth); the reader sees the roadmap and each gap's position. Mean error (0--3) and T2 correct
answers (of 28, both readers): full roadmap 1.75/25 (repeat 1.76/21); without Theorem~2 2.03/18, without
Theorem~4 2.03/23, without Theorem~3 1.74/19, without the comparison 1.53/23, other root nodes 1.66--1.78/20--23.
Adding one contracted unit: three high-surprise units 1.60, 1.69, 1.72; three low-surprise units 1.68, 1.74, 1.79.
T2 varies by up to 4 between identical runs, so only the Theorem~2 and Theorem~4 removals stand out.

\section{Further results}
\label{app:more}

\begin{figure*}[!tp]
  \centering
  \includegraphics[width=\textwidth]{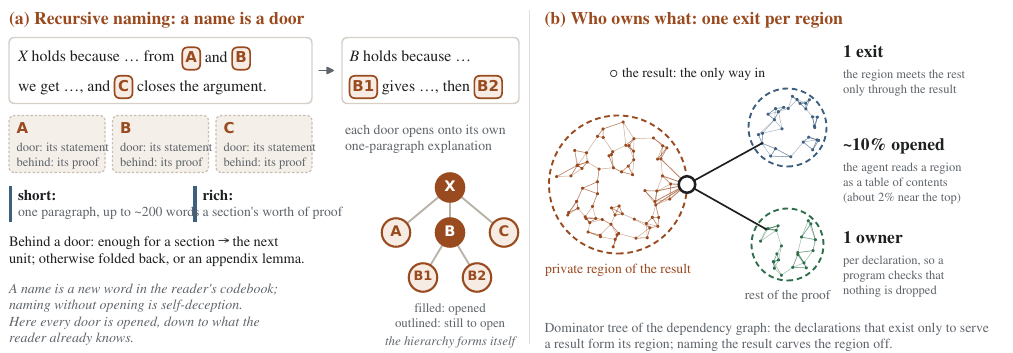}
  \caption{\textbf{Two ideas produce the hierarchy: names for what a summary leaves out, and ownership from the dominator tree.} (a)~\emph{Recursive naming}: a unit's
  one-paragraph summary refers to what it does not explain by names (doors). Behind each door is a statement
  and its proof; a door whose content fills a section becomes the next unit, with its own one-paragraph
  summary, otherwise it is folded back or proved in an appendix. (b)~\emph{Who owns what}: in the dominator
  tree of the dependency graph, the declarations that exist only to serve a result form its private region,
  which the rest of the proof reaches only through the result (one exit). Agents read regions as tables of
  contents and open about 10\% of a unit's region; each declaration has one owner, so coverage is checked by
  program.}
  \label{fig:doors}
\end{figure*}

\begin{table*}[!htbp]
\centering\footnotesize
\caption{\textbf{An independent hand-written reading has the same plan as our root roadmap, with no conflict.} A hand-written reading~\citep{holtz2026} vs.\ our root Proof Roadmap, one row per root box. $\checkmark$ same
step; $\approx$ same role, her own route; $s$ stated without derivation; $+$ left open in hers, proved in the Lean
proof and explained in ours; -- no counterpart, not needed on her route.}
\label{tab:holtz}
\setlength{\tabcolsep}{3pt}
\begin{tabular}{@{}>{\raggedright\arraybackslash}p{0.17\textwidth}>{\raggedright\arraybackslash}p{0.36\textwidth}>{\raggedright\arraybackslash}p{0.35\textwidth}c@{}}
\toprule
Our root box & Holtz & Relation & \\
\midrule
One-sided criterion (Thm 1) & Thm 1.1, averaged over $j^4$; Lemmas 2.1, 3.1 & ours pointwise, implies hers & $\approx$\\
Back to the count at $x$ & Lemma 4.1, prime number theorem at a huge $X$ & window lemma in ours & $\approx$\\
Comparison & (10) minus (11); Prop.~5.1 and (9) & same step & $\checkmark$\\
Short forms (Thm 2) & upper bound (10), from her supplement & same step, not derived in the note & $\checkmark$, $s$\\
Enough forms (Thm 3) & none: selected rank-$n$ subspace & not needed on her route & --\\
Integral forms are long (Thm 4) & lower bound (11), from her supplement & same step, not derived in the note & $\checkmark$, $s$\\
\quad its estimate & (A), left open & proved pointwise in ours & $+$\\
Layers: about $\sqrt{x}$ & $\sqrt{x}\le m<2\sqrt{x}$ stages, in (6) & stated; ours gives the reason & $s$\\
\bottomrule
\end{tabular}
\end{table*}

\begin{table}[!htbp]
\centering\footnotesize
\caption{\textbf{The Lean round trip found 32 issues in the original proof, none of them a logical error.} The 32 issues in the original proof (25 on the original side, plus 7 where our text repeated the
original's misleading wording). L.-b.: load-bearing (the proof depends on the difference).}
\label{tab:problems}
\begin{tabular}{@{}lrrl@{}}
\toprule
Kind & \# & L.-b. & Example \\
\midrule
(a) Name vs.\ content & 6 & 3 & \lean{StablyUnram} \\
(b) Boundary default & 10 & 1 & $v_p(0)=0$ \\
(c) Docstring vs.\ statement & 7 & 2 & \lean{isolation} \\
(d) Redundant or duplicate & 5 & 0 & copy of RH \\
(e) Hidden in definition & 4 & 0 & \lean{Shape} \\
\midrule
Total & 32 & 6 & \\
\bottomrule
\end{tabular}
\end{table}

\subsection{Independence of the rebuilds}
\label{sec:exp-indep}

The prose writers saw the original proofs; the Lean prover could not read them. No rebuilt proof is
identical to the original: apart from a few lines of abbreviations, no line is the same. Comparing each
rebuild with the original's own-layer code (comments stripped, local names normalised, lines of ${\ge}5$
tokens), the median longest common run is 12 proof tokens, against 7 for an unrelated theorem's original.
The rebuilds are a median 8.9 times longer and introduce 2,738 helper lemmas of their own (47 in the
originals). What both share is the forced interface: the statement, the cited results, the named objects.

\subsection{Correct definitions}
\label{sec:exp-def}

Back-translation imports a named object's Lean definition, so a prose definition that differs would go
unseen. We therefore wrote out every definition the statements depend on (1,320 named ones) and
back-translated each blindly. All 1,320 are certified in Lean: 1,177 are equal to their Lean definitions, 34
correspond to them by an audited canonical isomorphism, and 109 passed after their prose was fixed. This check
found 39 wrong entries among the 237 previously published definitions (Appendix~\ref{app:def}).

\subsection{Ablations: what the prover needs}
\label{sec:exp-abl}

The reported rebuilds gave the prover, besides the paper and the results it cites, all direct dependencies
and a list of the names the hidden proof cites. Neither is needed. Without the list, on 32 units (depths
1--10), 31 main proofs were completed, the same number as the original runs' first pass; the failure is the
largest unit. Given \emph{only} the paper and the results it cites, all 10 tested units (depths 1--9) were
rebuilt along the same proof route as before and passed the statement check, at a median $1.17\times$ the
input tokens. This is now the method's default (Appendix~\ref{app:hint}).

\subsection{Concise for a newcomer: the plain layer}
\label{sec:exp-plain}

The summaries are lossless for the reader but dense. For the 55 key theorems we add a paragraph in plain
words ($\le$140 words, project terms avoided or glossed), written by Claude Opus 5.5 and checked sentence by
sentence against the theorem's section by GPT-6.2 Sol: each sentence is supported, \emph{loose} (the checker
must name the false belief a reader would form) or wrong. \textbf{None of the 53 new paragraphs passed its
first check}: 86 loose sentences in 44 paragraphs, 10 wrong, 32 style problems and 16 unglossed terms.
Automatic revision fixed 29 within three rounds; the other 24 passed after edits guided by the checker's
notes. Adding precision to a loose sentence often created a new loose one; what converged was cutting
detail. This is the fidelity--plainness tension of \S\ref{sec:intro} measured at the sentence level. The
same check on the earlier Proof Roadmap page prose found 5 wrong claims, all ours, before publication (Appendix~\ref{app:plain}).

\begin{figure*}[!tp]
  \centering
  \includegraphics[width=\linewidth]{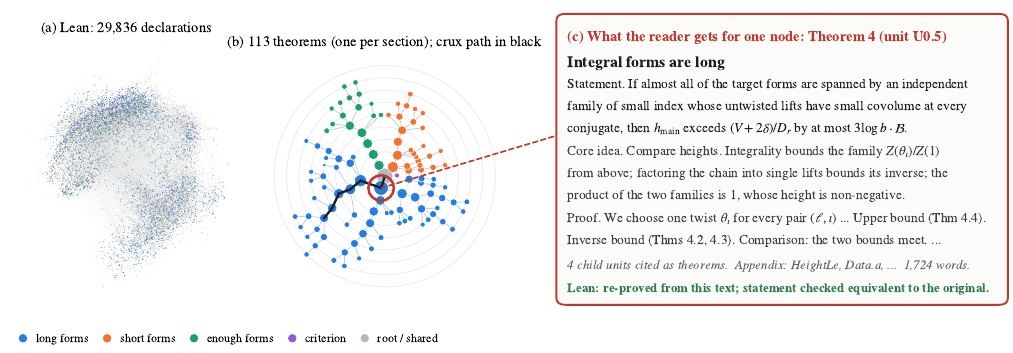}
  \caption{\textbf{From 29,836 declarations to 113 theorems in 10 levels.} (a)~The dependency closure of the root (29,836 declarations, 505,133 edges, 6,000 drawn). (b)~The
  Proof Breakdown of the 113 theorems: one ring per depth, node area $\propto$ subtree words; black: the crux
  path (Fig.~\ref{fig:why}); colour: top-level branch. (c)~What a reader gets for one node: Theorem~4's
  section, excerpted verbatim, rebuilt in Lean.}
  \label{fig:cloud}
\end{figure*}
\begin{figure}[!htbp]
  \centering
  \includegraphics[width=0.92\linewidth]{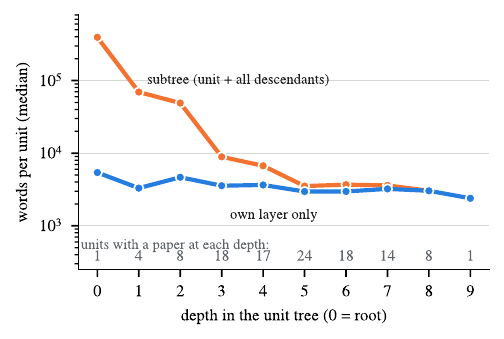}
  \caption{\textbf{Each theorem's own layer stays about one section at every depth, while its subtree grows toward the root.} Own-layer vs.\ subtree words per theorem, median by depth (log scale). Bottom row: theorems at
  each depth.}
  \label{fig:gran}
\end{figure}

\section{The plain layer and the Proof Roadmap page check}
\label{app:plain}

\textbf{Plain layer.} Inputs per theorem: its section of the Detailed Proof, its statement, parent and
children, the Proof Roadmap page (so that interpretive readings it already makes are allowed), and a style
sheet (content order: what it does, obstacle, idea with the named classical tool, mechanism; no constants,
no Lean names, no novelty claims). The checker is told that dropping hypotheses, constants and cases is not a
problem. Of the 53 paragraphs, 10 passed after one revision, 11 after two, 8 after three; 24 were then edited
and rechecked (up to five rechecks) until all passed. Final length: median 130 words (105--156; the three
pilot paragraphs predate the 140-word rule). Chinese versions are translations of the passing English.

\textbf{Page check.} The earlier Proof Roadmap page prose (Background first) was checked claim by claim against the
Detailed Proof. Five claims were wrong (among them the equivalence used for ``square-root'' cancellation,
which part of Stepanov's method plays which role, and the geometry of a zero-free region) and were fixed. A
separate check of our account of why the chain of lifts stops at length $\approx\sqrt{x}$ overturned our first
explanation (we had named a crude bound at the level prime; the binding constraints are two per-lift checks in
Theorem~4). Both are errors in newly written explanatory prose, not in the proof.

\section{The crux path}
\label{app:why}
\begin{figure}[!htbp]
  \centering
  \includegraphics[width=0.8\linewidth]{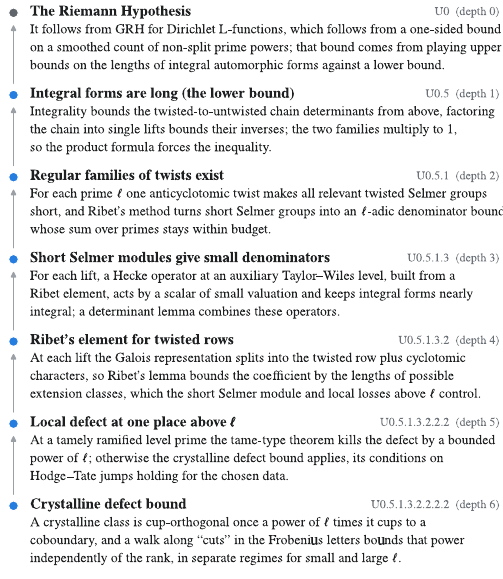}
  \caption{\textbf{The crux path: at each level, the theorem that carries its parent's main argument, and why it is needed.} The crux path as a chain of ``why'': from the root, at each level the child that carries the
  parent's main argument, with one sentence per unit paraphrasing its summary.}
  \label{fig:why}
\end{figure}
Starting from the root, at each level we take the child on which the parent's summary leans most; at every
step this is also the child with the largest subtree. The path runs through seven units at depths 0--6: the
Riemann Hypothesis reduces, via GRH for Dirichlet $L$-functions, to a one-sided bound that comes from playing
upper bounds on the lengths of integral automorphic forms against a lower bound; the lower bound (Theorem 4)
multiplies two families of chain determinants whose product is 1 and applies the product formula; it needs
regular families of twists, which come from short Selmer modules via Ribet's method; the local input is a
defect bound at one place above $\ell$, whose hard case is the crystalline defect bound, proved by a walk along
cuts in the Frobenius letters.

\section{Theorem tree and correspondence table}
\label{app:tree}
The 113 theorems in tree order, with their section number in the Detailed Proof, the unit id (which encodes
the path in the splitting history, so ids can skip numbers where units were merged or moved), a short title,
and the Lean theorem. Indentation follows depth. The three results cited as known are listed as
\emph{(cited)}, without a section number. The full correspondence (every declaration of the closure to its
unit, and every appendix entry to its Lean declaration) is in the product repository.
{\footnotesize\setlength{\tabcolsep}{3pt}
\begin{longtable}{@{}l l >{\raggedright\arraybackslash}p{0.33\linewidth} >{\raggedright\arraybackslash}p{0.27\linewidth}@{}}
\toprule
\S & Unit & Title & Lean theorem \\
\midrule\endhead
0 & \texttt{U0} & \hspace{0.0em}The Riemann Hypothesis & \nolinkurl{riemannHypothesis} \\
1 & \texttt{U0.1} & \hspace{0.6em}The one-sided criterion & \nolinkurl{entireL_ne_zero_of_primeError_le} \\
-- & \texttt{U0.2.1} & \hspace{0.6em}Behrend's sphere construction: a cyclic progression of length at \dots (cited) & \nolinkurl{exists_three_term_free} \\
2 & \texttt{U0.3} & \hspace{0.6em}Short forms & \nolinkurl{Data.short_forms} \\
2.1 & \texttt{U0.3.1} & \hspace{1.2em}The seesaw identity & \nolinkurl{Data.seesaw} \\
2.1.1 & \texttt{U0.3.1.3} & \hspace{1.8em}The iterated unfolding identity & \nolinkurl{Data.exists_isAdmissibleComb_unfolding} \\
2.1.1.1 & \texttt{U0.3.1.3.1} & \hspace{2.4em}Finite cuts with controlled cover multiplicities & \nolinkurl{Data.exists_stage_cut} \\
2.1.1.1.1 & \texttt{U0.3.1.3.1.1} & \hspace{3.0em}Support of the unfolded functions & \nolinkurl{Data.hasNearLines_of_unfoldStage_ne_zero} \\
2.1.2 & \texttt{U0.3.1.4} & \hspace{1.8em}The seesaw for one arrow pair & \nolinkurl{ArrowPair.integral_constTermAtT_mul} \\
2.2 & \texttt{U0.3.2} & \hspace{1.2em}Size of the composite lift & \nolinkurl{Data.weylNormSq_Bmu_le} \\
2.2.1 & \texttt{U0.3.2.1.1} & \hspace{1.8em}Galois conjugates of theta jets & \nolinkurl{Parameters.exists_semilinear_isJetConjugate} \\
2.2.1.1 & \texttt{U0.3.2.1.1.1} & \hspace{2.4em}Conjugates of translated theta generators & \nolinkurl{Parameters.exists_isJetConjugate_generator} \\
2.2.1.1.1 & \texttt{U0.3.2.1.1.1.1} & \hspace{3.0em}Tight frames give integral theta data & \nolinkurl{Parameters.exists_finitePart_of_isTightFrame} \\
2.3 & \texttt{U0.3.3} & \hspace{1.2em}Divisibility of the composite lift at a single prime & \nolinkurl{Data.exists_indexDvd_Bmu_divisible} \\
2.3.1 & \texttt{U0.3.3.1.1} & \hspace{1.8em}The Fourier identity at the level prime & \nolinkurl{Data.chain}\texttt{$_2$}\nolinkurl{_pairTranslates_eq_smul_chain} \\
2.3.2 & \texttt{U0.3.3.2.1} & \hspace{1.8em}Hecke translates of lift data at a marked set & \nolinkurl{Data.IsGoodDatum.mem_raises} \\
2.3.2.1 & \texttt{U0.3.3.2.1.1} & \hspace{2.4em}Divisibility of Schur jets at a non-split prime & \nolinkurl{norm_schurJet_le} \\
2.3.3 & \texttt{U0.3.3.2.2} & \hspace{1.8em}Hecke transfer through the chain at a marked prime & \nolinkurl{Data.IsGoodDatum.exists_hecke_transfer} \\
2.3.4 & \texttt{U0.3.3.3} & \hspace{1.8em}Elementary divisors of the scaled Hecke operator at a marked prime & \nolinkurl{Data.IsMarked.hasType_markOperator} \\
2.3.4.1 & \texttt{U0.3.3.3.1} & \hspace{2.4em}Elementary divisors of Frobenius-twisted Hecke operators & \nolinkurl{TwistingData.hasType_twisted_hecke} \\
2.3.4.1.1 & \texttt{U0.3.3.3.1.1} & \hspace{3.0em}Depth factorization of the matrix of translates & \nolinkurl{TwistingData.exists_depth_factorization} \\
2.3.4.1.2 & \texttt{U0.3.3.3.1.2} & \hspace{3.0em}An approximate projector modulo w$^{c}$ & \nolinkurl{TwistingData.exists_projector} \\
2.3.4.1.2.1 & \texttt{U0.3.3.3.1.2.1} & \hspace{3.6em}A Levi-invariant class mean & \nolinkurl{ClassMean.exists_mean} \\
2.3.4.1.2.2 & \texttt{U0.3.3.3.1.2.2} & \hspace{3.6em}In a row $\beta$ of the Levi-conjugated generic Frobenius operator, w$^{c}$ \dots & \nolinkurl{TwistingData.pow_dvd_coeff_conj_frobOperator} \\
2.3.4.1.3 & \texttt{U0.3.3.3.1.3} & \hspace{3.0em}Dimension of excess-free forms modulo p: the index of the \dots & \nolinkurl{TwistingData.index_mul_finrank_excessCond_le} \\
2.3.4.1.3.1 & \texttt{U0.3.3.3.1.3.1} & \hspace{3.6em}Dimension bound via a cone volume: over a field of characteristic \dots & \nolinkurl{TwistingData.finrank_excessCond_le_volume} \\
2.3.4.1.3.1.1 & \texttt{U0.3.3.3.1.3.1.1} & \hspace{4.2em}The root lemma & \nolinkurl{TwistingData.root_lemma} \\
2.3.4.1.3.2 & \texttt{U0.3.3.3.1.3.2.1} & \hspace{3.6em}The image of the interlacing cone under the Frobenius step map \dots & \nolinkurl{volume_inter_slab_eq_signed_sum} \\
2.3.4.1.4 & \texttt{U0.3.3.3.1.4} & \hspace{3.0em}Dimension of deep forms modulo p: the sum over d < M of the \dots & \nolinkurl{TwistingData.sum_finrank_deepForms_le} \\
3 & \texttt{U0.4} & \hspace{0.6em}Enough forms & \nolinkurl{Data.enough_forms} \\
3.1 & \texttt{U0.4.1} & \hspace{1.2em}Abstract filling theorem (second moment): if translates of a \dots & \nolinkurl{Filling.Fits.exists_translate_finrank_comap_le} \\
3.1.1 & \texttt{U0.4.1.1} & \hspace{1.8em}Second moment of the Poincar\'e series: the vector-fixer bootstrap & \nolinkurl{Filling.sum_le_of_positive_type} \\
3.1.1.1 & \texttt{U0.4.1.1.1} & \hspace{2.4em}The main-term estimate on a fixing set & \nolinkurl{Filling.energy_fixingSet_le} \\
3.1.1.1.1 & \texttt{U0.4.1.1.1.3} & \hspace{3.0em}Block bound by the top kernel: for open-cell data sharing the same \dots & \nolinkurl{Filling.IsFillingLevel.sum_blocks_le_topKernel} \\
3.1.1.1.2 & \texttt{U0.4.1.1.1.4} & \hspace{3.0em}Existence of a level for coherent degenerate terms & \nolinkurl{Filling.CharsAgree.exists_hasLevel} \\
3.1.1.1.2.1 & \texttt{U0.4.1.1.1.4.1} & \hspace{3.6em}Propagation of shared flag vectors along a coherent term & \nolinkurl{Filling.hasCommonFlagVector_of_le} \\
3.1.1.1.3 & \texttt{U0.4.1.1.1.5} & \hspace{3.0em}Coherent-pair bound: for a stable set of terms all of one level j, \dots & \nolinkurl{Filling.energy_le_of_level_pairs} \\
3.1.1.1.3.1 & \texttt{U0.4.1.1.1.5.1} & \hspace{3.6em}The class-size bound for amplitude sums of one level & \nolinkurl{Filling.enorm_amplitudeSum_le_classSize} \\
3.1.1.1.3.1.1 & \texttt{U0.4.1.1.1.5.1.1} & \hspace{4.2em}Open-cell bound for amplitude sums & \nolinkurl{Filling.enorm_amplitudeSum_le_classSize_top} \\
3.1.1.1.3.1.1.1 & \texttt{U0.4.1.1.1.5.1.1.1} & \hspace{4.8em}Open-cell estimate at one real place: if $\gamma$ lies in the open cell \dots & \nolinkurl{BesselSystem.open_cell} \\
3.1.1.1.3.1.2 & \texttt{U0.4.1.1.1.5.1.3} & \hspace{4.2em}Orbit bound for Schur integrals & \nolinkurl{Filling.tsum_schurIntegral_le} \\
3.1.1.1.3.1.2.1 & \texttt{U0.4.1.1.1.5.1.3.1} & \hspace{4.8em}The frame-volume kernel & \nolinkurl{exists_kernel_frameVolume_le} \\
3.1.1.1.3.2 & \texttt{U0.4.1.1.1.5.2} & \hspace{3.6em}Total pair weight at one level & \nolinkurl{Filling.sum_pairWeight_le} \\
3.1.1.1.3.2.1 & \texttt{U0.4.1.1.1.5.2.1} & \hspace{4.2em}Lattice-point count of labelled terms & \nolinkurl{Filling.tsum_invPowWeight_le_of_codim_le} \\
3.1.1.1.3.2.2 & \texttt{U0.4.1.1.1.5.2.2} & \hspace{4.2em}Averaged sublattice discriminants of the class lattices & \nolinkurl{Filling.sum_latticeDisc_inv_le} \\
3.1.1.1.3.3 & \texttt{U0.4.1.1.1.5.3} & \hspace{3.6em}The lifting lemma & \nolinkurl{Filling.exists_lifts_linkDiscSq_le} \\
3.1.1.1.3.4 & \texttt{U0.4.1.1.1.5.4} & \hspace{3.6em}The link-pairing estimate (inherited) & \nolinkurl{Filling.exists_link_split_le_classGauge} \\
-- & \texttt{U0.4.2.1} & \hspace{1.2em}Equality of multiplicities: the target forms on U(Y$_0$) and the good \dots (cited) & \nolinkurl{Data.finrank_rows_eq_finrank_goodForms} \\
4 & \texttt{U0.5} & \hspace{0.6em}Integral forms are long & \nolinkurl{Data.integral_forms_long} \\
4.1 & \texttt{U0.5.1} & \hspace{1.2em}Twists with few congruences & \nolinkurl{exists_isFitFamily} \\
4.1.1 & \texttt{U0.5.1.1.1} & \hspace{1.8em}A labelled column whose labels are the twisted labels of an apt \dots & \nolinkurl{IsLabelledColumn.isRow} \\
4.1.2 & \texttt{U0.5.1.2} & \hspace{1.8em}The twisting theorem: for finitely many rows and any exponent M, one \dots & \nolinkurl{exists_mFoldTwist_selmerLengthLe} \\
-- & \texttt{U0.5.1.2.2} & \hspace{2.4em}Integral L-value measures: for a ramified pair, the twisted Hecke \dots (cited) & \nolinkurl{Data.Pair.exists_isIntegralMeasure} \\
4.1.2.1 & \texttt{U0.5.1.2.3} & \hspace{2.4em}The anticyclotomic twisting theorem: given finitely many balanced \dots & \nolinkurl{exists_anticyclotomic_twist} \\
4.1.2.1.1 & \texttt{U0.5.1.2.3.1} & \hspace{3.0em}Tied auxiliary primes shrink Selmer modules & \nolinkurl{exists_isPencil} \\
4.1.2.1.1.1 & \texttt{U0.5.1.2.3.1.1} & \hspace{3.6em}The mirror lemma & \nolinkurl{IsPencil.length_le_of_unseen_class} \\
4.1.2.1.1.1.1 & \texttt{U0.5.1.2.3.1.1.1} & \hspace{4.2em}Isotropy lemma: dual homomorphisms whose pairing with a cocycle \dots & \nolinkurl{card_le_torsion_of_isotropic} \\
4.1.2.1.2 & \texttt{U0.5.1.2.3.4} & \hspace{3.0em}Large values of polynomials at points $\zeta$ - 1 & \nolinkurl{exists_root_of_unity_eval_large} \\
4.1.3 & \texttt{U0.5.1.3} & \hspace{1.8em}Ribet's method: the $\ell$-adic denominator of a space of lifts & \nolinkurl{denominatorLe_rowBudget} \\
4.1.3.1 & \texttt{U0.5.1.3.1} & \hspace{2.4em}Taylor--Wiles places in a triangle & \nolinkurl{exists_isPrimeTriangle} \\
4.1.3.1.1 & \texttt{U0.5.1.3.1.1} & \hspace{3.0em}Existence of reciprocity laws & \nolinkurl{exists_isLaw} \\
4.1.3.2 & \texttt{U0.5.1.3.2} & \hspace{2.4em}Ribet's element for twisted rows & \nolinkurl{ribet_columns} \\
4.1.3.2.1 & \texttt{U0.5.1.3.2.1} & \hspace{3.0em}Ribet's lemma to first order for congruent blocks and tied \dots & \nolinkurl{ribet_first_order} \\
4.1.3.2.1.1 & \texttt{U0.5.1.3.2.1.1} & \hspace{3.6em}Ribet's Cramer-rule construction. & \nolinkurl{exists_ribet_element_cramer} \\
4.1.3.2.1.2 & \texttt{U0.5.1.3.2.1.2} & \hspace{3.6em}Ties at auxiliary primes arranged in a triangle put F$\cdot$$\prod$\_{j$\in$I}X\_j \dots & \nolinkurl{exists_mem_fittingIdeal_block} \\
4.1.3.2.2 & \texttt{U0.5.1.3.2.2.1} & \hspace{3.0em}A local crystalline bound for cocycles obeying a family & \nolinkurl{relLength_obeyingCocycles_le} \\
4.1.3.2.3 & \texttt{U0.5.1.3.2.2.2} & \hspace{3.0em}Local loss at one place above $\ell$ & \nolinkurl{block_defect_le_at_place} \\
4.1.3.2.3.1 & \texttt{U0.5.1.3.2.2.2.1} & \hspace{3.6em}Tame types: an exponent independent of the ramification index & \nolinkurl{Lift.tame_types_exponent} \\
4.1.3.2.3.2 & \texttt{U0.5.1.3.2.2.2.2} & \hspace{3.6em}The crystalline defect bound & \nolinkurl{crystalline_defect_le} \\
4.1.3.2.3.2.1 & \texttt{U0.5.1.3.2.2.2.2.1} & \hspace{4.2em}The walk along cuts & \nolinkurl{Lift.KummerChart.PairingSide.SidePairing.scaledCupBounds_of_points_at_cuts} \\
4.1.3.2.3.2.1.1 & \texttt{U0.5.1.3.2.2.2.2.1.1} & \hspace{4.8em}Safety criterion: if elements x, w over $\ell$$^{e_1}$c and x' over \dots & \nolinkurl{Lift.Pairing.ScaledCupBounds.of_isSafe} \\
4.1.3.2.3.2.1.2 & \texttt{U0.5.1.3.2.2.2.2.1.2} & \hspace{4.8em}The safe move & \nolinkurl{Lift.KummerChart.PairingSide.SidePairing.isSafe_of_exponents} \\
4.1.3.2.3.2.2 & \texttt{U0.5.1.3.2.2.2.2.2} & \hspace{4.2em}Exponent bounds by cuts & \nolinkurl{Lift.KummerChart.PairingSide.SidePairing.scaledCupBounds_of_cut_windows} \\
4.1.3.2.3.2.2.1 & \texttt{U0.5.1.3.2.2.2.2.2.1} & \hspace{4.8em}Long gap: over an unramified chart, suppose $\ell$$^{\kappa}$ kills the cokernel \dots & \nolinkurl{Lift.KummerChart.PairingSide.pointsOver_nonempty_of_long_gap} \\
4.1.3.2.3.2.3 & \texttt{U0.5.1.3.2.2.2.2.3} & \hspace{4.2em}Crystalline classes with few low jumps & \nolinkurl{Lift.KummerChart.few_low_jumps} \\
4.1.3.2.3.2.3.1 & \texttt{U0.5.1.3.2.2.2.2.3.1} & \hspace{4.8em}Length lost to depth over an unramified chart & \nolinkurl{Lift.KummerChart.PairingSide.exists_relLength_deepConstants_le} \\
4.1.3.2.3.2.3.1.1 & \texttt{U0.5.1.3.2.2.2.2.3.1.1} & \hspace{5.4em}Raising the depth at one factor $\varphi$$^{a}$(E) & \nolinkurl{Lift.KummerChart.PairingSide.relLength_deepConstants_le} \\
4.1.3.3 & \texttt{U0.5.1.3.3} & \hspace{2.4em}The deformed trace at one auxiliary level & \nolinkurl{BaseLevel.exists_diagOp_mem_ellIntegralForms} \\
4.1.3.3.1 & \texttt{U0.5.1.3.3.1} & \hspace{3.0em}The one-prime tie at a Taylor--Wiles place & \nolinkurl{BaseLevel.exists_tie} \\
4.2 & \texttt{U0.5.2} & \hspace{1.2em}The determinant of the chain of lifts on the target forms is \dots & \nolinkurl{Data.volume_iota_eq_prod_liftVolume} \\
4.2.1 & \texttt{U0.5.2.1} & \hspace{1.8em}The triangle of lifts and descents & \nolinkurl{Data.exists_isTriangle} \\
4.2.1.1 & \texttt{U0.5.2.1.1} & \hspace{2.4em}One square & \nolinkurl{one_square} \\
4.2.1.1.1 & \texttt{U0.5.2.1.1.1.1} & \hspace{3.0em}Exchange for partner data with an implicit constant & \nolinkurl{exchange_of_partners} \\
4.2.1.1.1.1 & \texttt{U0.5.2.1.1.1.1.1} & \hspace{3.6em}Top of the tower: if the big space is the equal-rank block W$_1$ plus \dots & \nolinkurl{exists_stdExchange_top} \\
4.2.1.1.1.1.1 & \texttt{U0.5.2.1.1.1.1.1.1} & \hspace{4.2em}The exchange criterion & \nolinkurl{stdExchange_of_periods} \\
4.2.1.1.1.1.1.1 & \texttt{U0.5.2.1.1.1.1.1.1.1} & \hspace{4.8em}Vanishing of an equivariant lift on standard column data & \nolinkurl{IsEquivariantLift.apply_stdColDatum_eq_zero} \\
4.2.1.1.1.1.1.2 & \texttt{U0.5.2.1.1.1.1.1.1.3} & \hspace{4.8em}Vanishing of the Fourier coefficients at indices that are not negative & \nolinkurl{centreCoeff_eq_zero_of_not_negative} \\
4.2.1.1.1.1.2 & \texttt{U0.5.2.1.1.1.1.1.2} & \hspace{4.2em}Equal-rank constancy of the theta integral & \nolinkurl{thetaLarge_eq_apply_one_of_even_rank} \\
4.2.1.1.1.2 & \texttt{U0.5.2.1.1.1.1.2} & \hspace{3.6em}Removing hyperbolic planes from a standard exchange & \nolinkurl{exists_stdExchange_removing_planes} \\
4.2.1.1.2 & \texttt{U0.5.2.1.1.1.2} & \hspace{3.0em}The equal-rank ratio is independent of the character & \nolinkurl{exists_equalRankThetaRatio_value} \\
4.2.2 & \texttt{U0.5.2.2} & \hspace{1.8em}Uniqueness of the primitive label in a Hecke eigen-part & \nolinkurl{Data.occurringLabels_subsingleton} \\
4.2.3 & \texttt{U0.5.2.3} & \hspace{1.8em}Trace transfer for good forms & \nolinkurl{Data.trace_heckeOnGood_eq} \\
4.3 & \texttt{U0.5.3} & \hspace{1.2em}The cost of one lift & \nolinkurl{Data.heightLe_liftVolume_ratio} \\
4.3.1 & \texttt{U0.5.3.1} & \hspace{1.8em}Comparison forms: for the j-th lift there are integral forms $\Xi$\_$\vartheta$ \dots & \nolinkurl{exists_comparison_forms} \\
4.3.1.1 & \texttt{U0.5.3.1.1} & \hspace{2.4em}The twisted theta forms of one lift lie on one line & \nolinkurl{Data.cosetKernelSum_eq_fNatural} \\
4.3.1.2 & \texttt{U0.5.3.1.4} & \hspace{2.4em}Products of theta forms detect good forms & \nolinkurl{Data.eq_zero_of_integral_fNatural_tableTheta} \\
4.3.1.3 & \texttt{U0.5.3.1.7.1} & \hspace{2.4em}Integrality and size of the line multipliers & \nolinkurl{Data.lineMultiplier_integral_and_small} \\
4.3.2 & \texttt{U0.5.3.2} & \hspace{1.8em}Twisted Hecke values repay the directions & \nolinkurl{Data.heightLe_inv_heckeValueProd_div} \\
4.3.2.1 & \texttt{U0.5.3.2.2} & \hspace{2.4em}Some jet is no more divisible than predicted: for degrees n\_$\sigma$ near \dots & \nolinkurl{Data.depth_indicator_jet} \\
4.3.2.1.1 & \texttt{U0.5.3.2.2.1} & \hspace{3.0em}Sharpness of the divisibility of Taylor coefficients in the formal \dots & \nolinkurl{CMLattice.katz_divisibility_limit} \\
4.3.2.1.2 & \texttt{U0.5.3.2.2.2} & \hspace{3.0em}Frobenius packings at a nonsplit prime & \nolinkurl{Data.exists_isFrobPacking} \\
4.3.2.1.3 & \texttt{U0.5.3.2.2.3} & \hspace{3.0em}Paired derivatives of a theta product at a nonsplit prime & \nolinkurl{exists_hasLargeSplit_of_pairs} \\
4.3.2.1.3.1 & \texttt{U0.5.3.2.2.3.1} & \hspace{3.6em}Normal form of theta products at a nonsplit prime & \nolinkurl{Parameters.thetaProducts_normal_form} \\
4.3.2.1.3.1.1 & \texttt{U0.5.3.2.2.3.1.1} & \hspace{4.2em}Normal form of theta series at nonsplit primes & \nolinkurl{CMLattice.exists_formal_parameter} \\
4.3.2.1.4 & \texttt{U0.5.3.2.2.4} & \hspace{3.0em}If (d$\cdot$N$_1$)$^{6}$$\cdot$(R+1) $\le$ M, then for every ring homomorphism $\iota$ : $\mathbb{C}$ $\to$ \dots & \nolinkurl{Parameters.exists_isTightFrame} \\
4.3.2.2 & \texttt{U0.5.3.2.3} & \hspace{2.4em}Block test forms & \nolinkurl{Data.exists_test_form_inner_kernelForm} \\
4.3.2.2.1 & \texttt{U0.5.3.2.3.1} & \hspace{3.0em}Theta periods of false lifts vanish: if a form $\Xi$ on the definite \dots & \nolinkurl{stdClassSum_period_eq_zero} \\
4.3.2.2.1.1 & \texttt{U0.5.3.2.3.1.1} & \hspace{3.6em}The tower of descents for false lifts & \nolinkurl{descentsVanish_hypSum} \\
4.3.2.2.1.1.1 & \texttt{U0.5.3.2.3.1.1.1} & \hspace{4.2em}Vanishing of descents from reflection sums and the auxiliary datum & \nolinkurl{AuxPair.descentsVanish_of_reflectionSum} \\
4.3.2.2.1.1.2 & \texttt{U0.5.3.2.3.1.1.2} & \hspace{4.2em}Descents up a tower of hyperbolic planes & \nolinkurl{descentsVanish_add_planes} \\
4.4 & \texttt{U0.5.4.1} & \hspace{1.2em}Crude rows: integral twisted lifts and bounded conjugates & \nolinkurl{Data.crude_rows} \\
4.4.1 & \texttt{U0.5.4.1.1} & \hspace{1.8em}Twisted lift pairings are stage-0 grid periods & \nolinkurl{Data.exists_isTidy_integral_eq_gridPeriod} \\
4.4.1.1 & \texttt{U0.5.4.1.1.1} & \hspace{2.4em}Deep-level restrictions detect forms on Y$_0$: for a suitable real \dots & \nolinkurl{Data.eq_zero_of_orthogonal_gridLevelForms} \\
4.4.1.1.1 & \texttt{U0.5.4.1.1.1.1} & \hspace{3.0em}Restrictions of deep-level forms detect forms of large-gap type & \nolinkurl{eq_zero_of_petersson_restrict_eq_zero} \\
4.4.2 & \texttt{U0.5.4.1.2} & \hspace{1.8em}Climbing the grid & \nolinkurl{Data.gridPeriod_climb} \\
4.4.2.1 & \texttt{U0.5.4.1.2.1} & \hspace{2.4em}Crossing a square & \nolinkurl{Data.IsTidy.exists_square_move} \\
\bottomrule

\end{longtable}}

\end{document}